\documentclass[11pt]{article}

\usepackage[margin=1in]{geometry}
\usepackage[T1]{fontenc}
\usepackage[utf8]{inputenc}
\usepackage{lmodern}
\usepackage{microtype}
\usepackage{amsmath,amssymb}
\usepackage{graphicx}
\usepackage{booktabs}
\usepackage{tabularx}
\usepackage{multirow}
\usepackage{xcolor}
\usepackage{enumitem}
\usepackage{parskip}
\usepackage{caption}
\usepackage{listings}
\usepackage{marvosym}
\usepackage[authoryear,round]{natbib}
\usepackage{authblk}
\usepackage[colorlinks=true,linkcolor=blue!60!black,citecolor=blue!60!black,urlcolor=blue!60!black]{hyperref}
\usepackage[capitalise,nameinlink]{cleveref}

\graphicspath{{figures/}}
\setlist{itemsep=2pt,topsep=4pt}

\newif\ifshowtodos\showtodostrue
\newcommand{\todo}[1]{\ifshowtodos{\color{red!70!black}\textbf{[TODO: #1]}}\fi}

\newcommand{\acumen}{\texttt{acumen}}
\newcommand{\fable}{Fable}
\newcommand{\astra}{Astra}
\newcommand{\dc}{\texttt{decoupler}}

\newcommand{\beginsupplement}{%
  \setcounter{figure}{0}\renewcommand{\thefigure}{S\arabic{figure}}%
  \setcounter{table}{0}\renewcommand{\thetable}{S\arabic{table}}}

\title{\textbf{\acumen{}: optimizing package-specific agentic skills}}

\author[1,2,\Letter]{Pau Badia-i-Mompel}
\author[2,3]{Severin Dicks}
\author[2,4,5,6]{Tim Treis}
\author[4,5,7]{Fabian J. Theis}
\author[1,8]{Anshul Kundaje}

\affil[1]{Department of Genetics, Stanford University, Stanford, CA, USA}
\affil[2]{scverse, \url{www.scverse.org}}
\affil[3]{NVIDIA Corporation, Santa Clara, CA, USA}
\affil[4]{Institute of Computational Biology, Computational Health Center, Helmholtz Munich, Munich, Germany}
\affil[5]{TUM School of Life Sciences, Technical University of Munich, Freising, Germany}
\affil[6]{Broad Institute of MIT and Harvard, Cambridge, MA, USA}
\affil[7]{TUM School of Computation, Information and Technology, Technical University of Munich, Garching, Germany}
\affil[8]{Department of Computer Science, Stanford University, Stanford, CA, USA}

\affil[\Letter]{Correspondence: \href{mailto:paubim@scverse.org}{paubim@scverse.org}}

\date{}

\begin{document}
\maketitle

\begin{abstract}
\noindent
General-purpose coding agents can use written instructions
(agent skills) to acquire package-specific knowledge
without modifying model parameters.
It remains unclear whether most available skills improve
agent performance on relevant tasks or whether agents
even decide to load them.
Here, we introduce \acumen{}, a framework for developing
and optimizing package-specific skills through iterative,
quantitative evaluation across agent models.
\acumen{} measures task success, skill loading, and
execution cost on curated tasks and iteratively refines
instructions using feedback from agent failures,
optionally supported by wiki-style long-term memory.
The best-performing version is selected using validation
tasks, evaluated on held-out test instances, and can be
distributed with the package.
We applied \acumen{} to \dc{}, a Python package for
enrichment analysis of omics data.
We generated and optimized skills independently using
Claude \fable{}~5.1 and GPT-6 \astra{}, and evaluated
them across seven agent models from Anthropic and OpenAI.
Skills generated from the codebase with a single prompt,
without further optimization, provided no significant
improvement over the no-skill baseline.
In contrast, skills optimized using Claude \fable{}~5.1
increased mean held-out task success across models
from 54\% without skills to 93\% and the mean skill
loading rate from 45\% with unoptimized skills to 85\%.
Optimization improved performance across all seven
models and both providers without increasing the
mean cost per agent run.
Outcomes depended strongly on the optimization model,
with skills optimized using GPT-6 \astra{} achieving
mean held-out task success of only 62\% and a mean
skill loading rate of 56\%.
These findings establish \acumen{} as a framework for
generating, empirically validating, and distributing
package-specific agent skills that improve agent
reliability when using specialized scientific software.
\end{abstract}

\section{Introduction}
\label{sec:intro}

General-purpose coding AI agents, such as Claude Code and Codex, are increasingly
proficient at solving complex tasks across diverse fields, owing to their extensive
pre- and post-training on large-scale, heterogeneous datasets
\citep{li2026evaluatingtesttimescalinggeneral}.
While this makes them highly versatile generalists, their performance remains limited
on domain-specific tasks that are absent or underrepresented in their training data,
such as effectively using newly released or highly specialized scientific software
\citep{Nair2026.04.06.716850}.
Moreover, fine-tuning these models for specialized domains is often impractical, as
many are proprietary and, even when their weights are publicly available, the
computational cost of adapting them to each narrow area of expertise can be
prohibitive.

To bridge this gap, general-purpose coding agents can use agent skills
\citep{anthropic2025skills}, which provide reusable, domain-specific workflows,
instructions, and supporting code, enabling the accumulation of specialized knowledge
independently of model parameters. Each skill is organized as a directory containing
a \texttt{SKILL.md} entry-point file and, optionally, additional reference files and
supporting resources.
Skills follow a progressive disclosure approach, in which the
agent initially accesses only a brief description of each skill to determine its
relevance to the task at hand.
The agent then decides whether to retrieve additional
instructions and supporting resources, progressively
introducing detailed domain-specific knowledge into its
context only when needed, thereby avoiding unnecessary
token consumption.

However, dedicated agent skills are not yet widely available
for open-source scientific software packages, leaving coding agents to
infer appropriate usage from documentation, source code, and
trial and error. This process can be time- and token-intensive
without ensuring adherence to package-specific best practices.
Existing package-specific
skills are typically either handcrafted, requiring substantial manual effort that is
difficult to scale, or generated with the assistance of coding agents. In both cases,
there is limited evidence that agents reliably discover and load these skills or that
they improve task performance when used.

A natural alternative is to optimize skills automatically from observed agent
behavior. A closely related line of work is prompt optimization, exemplified by GEPA
\citep{agrawal2026gepa}, which reflects on execution traces in natural language to
iteratively rewrite the prompts of a language-model program. However, GEPA optimizes single prompts rather than multi-file agentic skills. 
Several recently proposed frameworks extend this idea to agent skills, including
EvoSkill \citep{evoskill2026}, Trace2Skill \citep{trace2skill2026}, SkillOpt
\citep{skillopt2026}, and WikiSkill \citep{wikiskill2026} (\cref{tab:frameworks}).
However, these frameworks primarily target general-purpose
benchmarks involving document and spreadsheet processing, mathematical reasoning, or
embodied tasks, rather than the use of specific software packages. Furthermore, they
typically optimize skills for a single agent model and only subsequently evaluate
transfer to other models. Their evaluations also inject skills directly into the
agent's context, without measuring whether agents autonomously
discover and load them. Finally, these frameworks do not address the packaging and
distribution of optimized skills alongside the software they are intended to support.

\begin{table}[t]
\centering
\small
\caption{Comparison of \acumen{} with prompt and skill optimization frameworks. For
each framework, the table shows whether it optimizes skills for a specific software
package (package-specific), whether skills contain multiple files (multi-file skill),
whether agents load skills themselves and the load rate is reported (loading
measured), whether a single run learns from several agent models (multi-model panel),
whether costs are tracked in dollars, whether the optimizer keeps notes or past
outcomes across iterations (persistent memory), whether code is publicly available,
and whether the skill can be distributed with the package.}
\label{tab:frameworks}
\setlength{\tabcolsep}{0pt}
\begin{tabular*}{\linewidth}{@{\extracolsep{\fill}}l cccccccc@{}}
\toprule
 & \begin{tabular}[b]{@{}c@{}}Package-\\specific\end{tabular}
 & \begin{tabular}[b]{@{}c@{}}Multi-file\\skill\end{tabular}
 & \begin{tabular}[b]{@{}c@{}}Loading\\measured\end{tabular}
 & \begin{tabular}[b]{@{}c@{}}Multi-model\\panel\end{tabular}
 & \begin{tabular}[b]{@{}c@{}}Cost in\\dollars\end{tabular}
 & \begin{tabular}[b]{@{}c@{}}Persistent\\memory\end{tabular}
 & \begin{tabular}[b]{@{}c@{}}Code\\released\end{tabular}
 & \begin{tabular}[b]{@{}c@{}}Ships with\\package\end{tabular} \\
\midrule
GEPA        &            &            &            &            & \checkmark &            & \checkmark &            \\
EvoSkill    &            & \checkmark &            &            & \checkmark & \checkmark & \checkmark &            \\
Trace2Skill &            & \checkmark &            &            &            &            & \checkmark &            \\
SkillOpt    &            &            &            &            &            & \checkmark & \checkmark &            \\
WikiSkill   &            & \checkmark &            &            &            & \checkmark &            &            \\
\midrule
\acumen{} (this work) & \checkmark & \checkmark & \checkmark & \checkmark & \checkmark & \checkmark & \checkmark & \checkmark \\
\bottomrule
\end{tabular*}
\end{table}

Here we present \acumen{}\footnote{\url{https://github.com/scverse/acumen}},
a framework for developing and optimizing agent skills
for individual Python packages (\cref{fig:overview}).
\acumen{} evaluates each skill version across a panel of
agent models from multiple providers using curated tasks
divided into training, validation, and test splits.
For each run, it records whether the agent loads the skill,
the execution cost, and the full interaction transcript.
A separate agent analyzes the training transcripts to
iteratively refine the skill, while the validation split
is used to select the best-performing version.
The selected skill is finally evaluated on the held-out
test split and can be distributed alongside the Python
package.

We apply \acumen{} to \dc{} \citep{badia2022decoupler},
a scverse \citep{virshup2023scverse} package for enrichment
analysis. We use Claude \fable{}~5.1 and GPT-6 \astra{}
to independently generate and optimize skills for \dc{},
and evaluate their effectiveness across seven agent models
from Anthropic and OpenAI.

Our main contributions and findings are:

\begin{enumerate}
\item We introduce \acumen{}, an open-source framework for optimizing package-specific
agent skills across multiple agent models, with explicit measurement of skill loading,
task performance, and cost (\cref{sec:acumen}).
\item We show that skills inferred directly from a package's
codebase, without evaluation-driven refinement on training
tasks, offer no significant improvement over the no-skill
baseline. Agents load these skills half the time and, when they do,
the instructions offer little benefit to task success (\cref{sec:draft}).
\item We demonstrate that iterative optimization based on
agent failures substantially improves performance on
held-out tasks, with gains consistently observed across
all evaluated agent models, regardless of whether they
belong to the Anthropic or OpenAI model families
(\cref{sec:optimization}).
\item We find that optimization outcomes depend strongly on
the agent model used to develop skills, with Claude
\fable{}~5.1 outperforming GPT-6 \astra{}, and trace these
differences to the quality and content of their initial
skill drafts (\cref{sec:meta}).
\item We show that incorporating wiki-style long-term
memory into the skill optimization process provides no
measurable benefit in this setting, and quantify the
computational cost of skill optimization
(\cref{sec:wiki,sec:cost}).
\end{enumerate}

\section{\acumen{}}
\label{sec:acumen}

\begin{figure}[ht!]
\centering
\includegraphics[width=\linewidth]{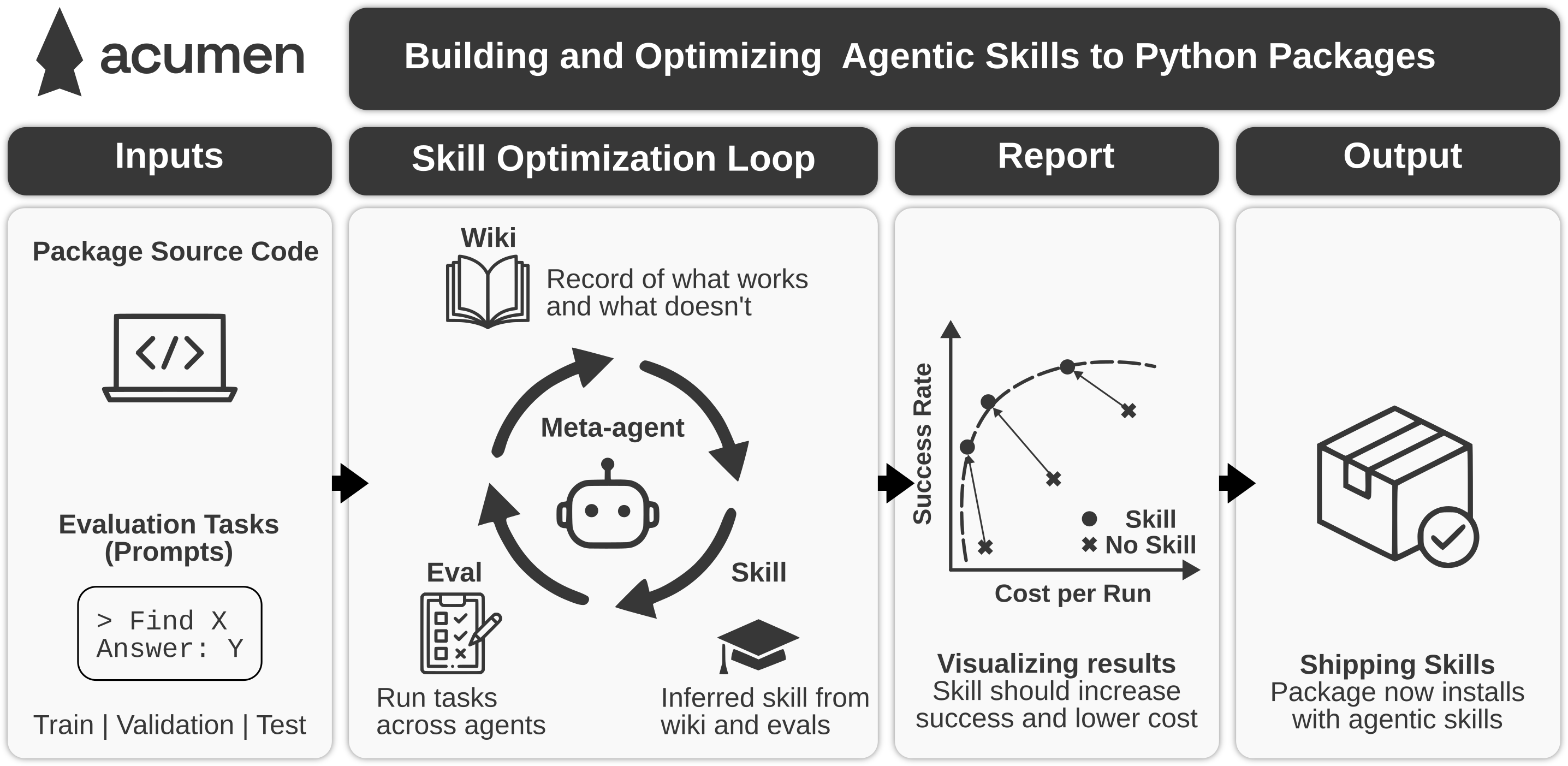}
\caption{Overview of \acumen{}. Given the package source
code and a set of evaluation tasks divided into training,
validation, and test splits, a panel of agents initially
attempts the training tasks in parallel without a skill.
A separate agent, which we refer to as the meta-agent,
analyzes their failures to generate an initial skill.
The skill is subsequently evaluated by the same panel
of agents and iteratively refined by the meta-agent,
optionally using a wiki to retain knowledge of what
does and does not work across iterations.
The report compares task success, skill loading, and
execution cost across evaluation conditions, and the
best-performing skill is selected using validation tasks,
evaluated on held-out test tasks, and can be distributed
alongside the package.}
\label{fig:overview}
\end{figure}

\paragraph{Overview.}
\acumen{} takes a Python package and a set of evaluation
tasks divided into training, validation, and test splits,
and develops a package-specific skill through iterative
optimization (\cref{fig:overview}).
In the first epoch, a panel of agent models attempts the
training tasks in parallel without a skill.
A separate agent, which we refer to as the meta-agent,
analyzes the resulting interaction transcripts to identify
successful strategies and sources of failure, and uses
these insights together with the package source code to
generate an initial skill.
In subsequent epochs, the panel of agents attempts the
training tasks with the current skill version, and the
meta-agent iteratively refines its instructions based on
the resulting transcripts.
Each newly generated skill version is evaluated on the
validation split.
Optimization stops when validation success fails to improve
by more than five percentage points for two consecutive
epochs, reaches 100\%, or after a maximum of ten epochs.
The skill version with the highest validation success is
selected, regardless of whether its improvement exceeded
the stopping threshold, and evaluated once on the held-out
test split alongside a no-skill baseline.
The entire process is executed with a single command,
\texttt{acumen fit}.

\paragraph{Tasks and splits.}
Each task consists of a natural-language request with a known, exact answer that can be obtained either through general knowledge of the Python package and its recommended practices or by executing the package.
For each task type, training, validation, and test instances
exercise the same package functionality but differ in the specific request, such as using
different datasets or function parameters. This allows evaluation of the same underlying
workflow while reducing the possibility of memorizing task-specific answers.
Agent responses are graded by exact string match against the expected answer,
so incorrect preprocessing, analysis, or output formatting can result in failure.
To prevent information leakage during optimization, the meta-agent has access only to
training transcripts. \acumen{} provides staged copies of the training runs, restricts
access to the original run directory, and blocks file access to validation runs.
Task
definitions can be drafted automatically using the command \texttt{acumen tasks},
but require manual
review and refinement by someone familiar with the package to ensure that they cover
relevant functionality and edge cases, require actual package execution, and have correct
expected answers.

\paragraph{Agent panel and sandbox.}
Each skill version is evaluated using a panel of agent models, with each run performed
in a fresh sandbox. The sandbox provides an isolated home directory, internet access,
and the target Python package installed in a virtual environment, but no direct access
to the package's source code. Evaluations are conducted under two conditions.
In the baseline condition, the agent operates without the skill. In the skill condition,
the skill directory is copied to the agent's designated skill location
(\texttt{.claude/skills} for Claude Code and \texttt{.agents/skills} for Codex),
allowing the agent to discover and load it while solving the task. Any pre-existing
skills bundled with the package are removed in both conditions to prevent them from
influencing the results.
To account for variability across runs, each evaluation is performed with multiple
replicates (three by default), resulting in a total of
$2 \times N_{\mathrm{tasks}} \times N_{\mathrm{models}} \times N_{\mathrm{replicates}}$
runs per evaluation round.
For each run, \acumen{} records task success, whether
the skill was loaded, token usage, estimated cost, execution time, and the number
of agent steps.

\paragraph{Meta-agent.}
The meta-agent is a coding agent that generates and iteratively refines the skill
based on observed agent failures. It operates in a sandbox with access to the
package's source code and a Python environment in which the package is installed.
In the first epoch, it generates an initial skill using the package source and
training transcripts from the no-skill baseline, allowing it to identify common
errors before writing the skill. In subsequent epochs, it revises the previous
skill version using its training transcripts, together with a summary of task
success and skill loading for each run. The meta-agent can also execute Python
code to verify its proposed instructions. To prevent pre-existing guidance
from influencing skill generation or refinement, any skills or agent-guidance
files bundled with the package are removed from the source code made available
to the meta-agent.
Optionally, the meta-agent can also access a wiki that accumulates knowledge
from training runs across epochs. The wiki is maintained by separate meta-agents,
one per task, which analyze the training transcripts after each epoch and
update their entries with observations of agent behavior, skill loading rates,
and hypotheses explaining task successes and failures. Each entry also includes
a deterministic comparison of the function calls and arguments used in
successful and failed runs. This provides the meta-agent with a structured
summary of previous evaluations alongside the raw transcripts. The effect
of this optional memory mechanism is evaluated in \cref{sec:wiki}.
The prompts used for skill generation, refinement,
and wiki updates are provided in \cref{app:prompts}.

\paragraph{Shipping.}
Once the best-performing skill version has been selected,
the command \texttt{acumen ship}
uses a meta-agent to integrate it into the target Python package. The meta-agent
adds a \texttt{<package>-install-skills} console script that allows users to
install the skill into the designated directory of their coding agent
(Claude Code, Codex, or a custom location). The integration is validated by
building the package as a wheel in a fresh environment, installing it, and
verifying that the skill can be installed from the distributed package.
For packages hosted on GitHub, the changes are submitted as a pull request.

\section{Experimental setup}
\label{sec:setup}

\paragraph{Package and tasks.}
As a case study, \acumen{} was applied to \dc{} version 2.3.1
\citep{badia2022decoupler}, a scverse \citep{virshup2023scverse} Python
package for enrichment analysis of omics data, including the inference
of transcription factor and pathway activities. The package combines
specialized analytical workflows with domain-specific knowledge about
the appropriate use of prior-knowledge resources, making it a suitable
test case for skill optimization. In particular, successful analyses
often depend on following a specific sequence of operations and applying
appropriate preprocessing and filtering steps, which general-purpose
coding agents may overlook.

Based on extensive knowledge of the package, eight tasks were manually
curated to cover workflows of varying difficulty (\cref{tab:tasks}).
Easy tasks assess knowledge of recommended practices for using the package,
while medium tasks require executing relatively simple workflows involving
a few API calls. Hard tasks involve more complex workflows that require
multiple API calls in a specific order, together with appropriate
preprocessing, filtering, or other domain-specific decisions.
Each task has training, validation, and test instances that exercise the
same underlying workflow but differ in their inputs, parameters, or
requested outputs (\cref{app:tasks}). Tasks were manually curated rather
than generated using \texttt{acumen tasks} to ensure that they reflect
meaningful use cases and appropriate analytical practices. Without
sufficient domain knowledge, automatically generated tasks risk
rewarding incorrect workflows and directing optimization toward
undesirable agent behavior (\cref{sec:discussion}).

\begin{table}[t]
\centering
\small
\caption{Benchmark tasks for \dc{}~2.3.1. Answers are graded by exact match. The test
instance is summarized; all instances are listed in \cref{app:tasks}. No-skill success is
pooled over all agents and runs on the test split.}
\label{tab:tasks}
\begin{tabularx}{\linewidth}{@{}l l X l r@{}}
\toprule
Task & Difficulty & What the test instance asks & Answer & No skill \\
\midrule
\texttt{license} & Easy & Whether an academic user may use the prior-knowledge databases shipped with \dc{} & choice & 82\% \\
\texttt{plots} & Easy & How the agent should visualize results obtained with \dc{} & choice & 74\% \\
\texttt{species} & Easy & Whether the databases can be used with a zebrafish dataset & choice & 95\% \\
\midrule
\texttt{bulk} & Medium & Top 5 SOX transcription factors activated in treated vs.\ control bulk samples (\texttt{hsctgfb}) & ranked list & 64\% \\
\texttt{scell} & Medium & Top 5 hallmark pathways in B cells vs.\ other cell types (\texttt{pbmc3k}) & ranked list & 64\% \\
\texttt{sctraj} & Medium & Top 5 Zfp transcription factors associated with a differentiation trajectory (\texttt{erygast1k}) & ranked list & 57\% \\
\midrule
\texttt{psbulk} & Hard & Top 5 transcription factors in monocytes of COVID-19 patients vs.\ controls (\texttt{covid5k}) & ranked list & 2\% \\
\texttt{spatial} & Hard & Top 5 transcription factors in one niche of a spatial transcriptomics slide vs.\ the others (\texttt{msvisium}) & ranked list & 0\% \\
\bottomrule
\end{tabularx}
\end{table}

\paragraph{Evaluation agents.}
The evaluation panel consisted of seven models from two families, Claude
from Anthropic and GPT from OpenAI, spanning a range of capabilities
and costs. These included smaller, more efficient models
(Claude Haiku~4.5 and GPT-6 Luna), intermediate models (Claude Sonnet~5.5,
Claude Opus~5.5, and GPT-6.1 Sol), and larger, state-of-the-art models
(Claude Fable~5.1 and GPT-6 Astra). Claude models ran using the
Claude Code agent harness, while GPT models used Codex.
Each task-model pair was evaluated with three replicates per split,
resulting in $8 \times 7 \times 3 = 168$ runs without the skill
and another 168 runs with the skill, for a total of 336 runs per
evaluation round. Each run was limited to 40 agent turns and a
maximum cost of \$3 to prevent agents from becoming stuck in
unproductive execution loops.

\paragraph{Meta-agents and conditions.}
The two most capable models in the evaluation panel, Claude Fable~5.1
(\fable{}, using Claude Code) and GPT-6 Astra (\astra{}, using Codex),
were also selected as meta-agents. Unlike the agents solving evaluation
tasks, meta-agents analyzed training transcripts to generate and refine
skills or to maintain the optional wiki. Throughout this study,
\emph{meta-agent} or \emph{skill author} refers to these roles, while
\emph{agent} or \emph{skill user} refers to models solving evaluation tasks.
Four experimental conditions were compared. In \emph{no-skill}, agents
solved tasks without a skill. In \emph{no-optimize}, the meta-agent
generated a single skill draft from the package source without iterative
refinement. In \emph{optimize}, the meta-agent iteratively refined the
skill using training transcripts. Finally, \emph{optimize-wiki} extended
this process with the optional wiki memory. For each meta-agent and
optimization condition, three independent optimization runs were
performed to account for the stochastic nature of agent behavior and
assess the consistency of optimization outcomes across independent optimization
trajectories. Each run also included its own no-skill baseline on every
split, allowing skill performance to be compared against agents
evaluated under the same experimental setup.

\paragraph{Metrics.}
The primary metric was test success, measured as the fraction of runs
producing the exact expected answer. To assess skill effectiveness,
we also measured the skill load rate, defined as the fraction of runs
in which the agent loaded the skill, and the change in task success
conditional on skill loading. The latter was computed by comparing
each run in which the skill was loaded against the no-skill success
rate for the same task and agent model within the same optimization
run, and averaging these differences across loaded runs. This
distinction allowed us to assess whether skills improved performance
when actually used, independently of how frequently agents chose to
load them. We also recorded the epoch of the selected skill version
and the estimated monetary costs of task evaluation and skill
optimization. Costs were estimated from recorded token usage at the
providers' API list prices as of 28 October 2026
(Anthropic\footnote{\url{https://web.archive.org/web/20261028215334/https://platform.claude.com/docs/en/about-claude/pricing}};
OpenAI\footnote{\url{https://web.archive.org/web/20261029011856/https://developers.openai.com/api/docs/pricing}}).

\paragraph{Statistics.}
The independent optimization run was used as the unit of replication.
Uncertainty was quantified using 95\% bootstrap confidence intervals
obtained by resampling optimization runs.
Skill performance was compared against the
corresponding no-skill baseline using paired $t$-tests, while
differences between meta-agents were assessed using Welch's $t$-tests.
Where multiple comparisons were performed, $p$-values were adjusted
using the Benjamini--Hochberg procedure within each metric or figure
panel, as indicated in the corresponding captions.

\section{Results}
\label{sec:results}

\subsection{Skills drafted from the codebase barely help}
\label{sec:draft}

We first evaluated whether a single skill generated from the package
source alone, without access to transcripts of agent runs or iterative
optimization, could improve agent performance. This setting reflects
a common approach to skill generation, in which users simply prompt
their preferred coding agent to write a skill directly from a software
repository. For each meta-agent, we independently generated three
drafts, which were evaluated against the no-skill baseline on the
held-out test split.

\begin{figure}[t]
\centering
\includegraphics[width=\linewidth]{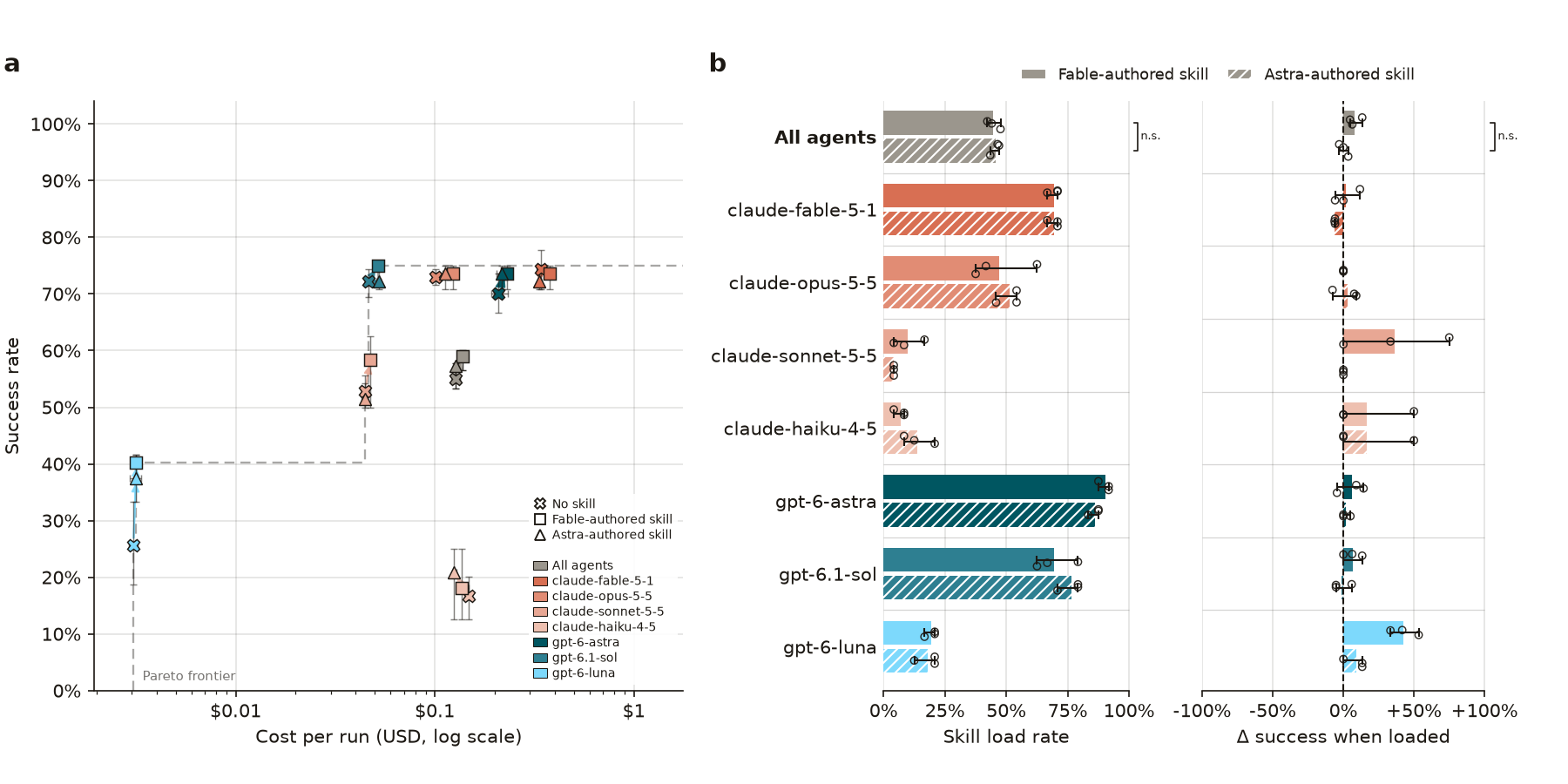}
\caption{Performance of skills drafted from the package source without
optimization on the held-out test split.
\textbf{a}, Task success rate against mean cost per agent run (log scale)
for each agent model and all models pooled (grey), comparing no skill
(crosses), \fable{}-authored drafts (squares), and \astra{}-authored
drafts (triangles). Markers represent means across independent runs
(no skill, $n = 6$; \fable{}, $n = 3$; \astra{}, $n = 3$), with
whiskers indicating 95\% bootstrap confidence intervals. The dashed
line indicates the Pareto frontier.
\textbf{b}, Skill load rate (left) and change in task success
conditional on loading (right), shown for each agent model and all
models pooled (grey). The change was calculated by comparing each run in
which the skill was loaded against the no-skill success rate for the
same task and agent model within the same optimization run. Bars
represent means across independent runs, whiskers indicate 95\%
bootstrap confidence intervals, and dots represent individual runs.
Brackets indicate comparisons between meta-agents using Welch's
$t$-test (n.s., $p \geq 0.05$).}
\label{fig:draft}
\end{figure}

Neither meta-agent produced skill drafts that significantly improved task
success (\cref{fig:draft}a). Pooled across all agent models, test success
was 54\% without a skill, compared with 59\% for \fable{}-authored
drafts and 57\% for \astra{}-authored drafts (paired $t$-tests,
BH-adjusted $p = 0.37$ and $p = 0.38$, respectively). The difference
between meta-agents was also not significant ($p = 0.38$).
Similarly, the mean cost per agent run remained largely unchanged,
at \$0.127 without a skill, \$0.138 with \fable{}-authored drafts,
and \$0.127 with \astra{}-authored drafts, with no significant
differences relative to the baseline. Overall, the drafts produced
little improvement in the success--cost trade-off across agent models.

One limitation was that agents frequently failed to load the drafts
(\cref{fig:draft}b). The average skill load rate was 45\% for
\fable{}-authored drafts and 46\% for \astra{}-authored drafts,
with no significant difference between them ($p = 0.64$).
However, loading varied considerably across agent models, with
more capable models generally exhibiting higher load rates.
GPT-6 Astra loaded the drafts in approximately 90\% of runs,
whereas Claude Sonnet~5.5 and Haiku~4.5 loaded them in only
4--14\% of runs, and GPT-6 Luna in approximately 19\%.
Thus, the availability of a skill did not guarantee that an agent
would discover and use it, particularly for less capable models.

Even when loaded, the skill drafts provided limited benefits. Relative
to the corresponding no-skill baseline, success increased by an
average of 8 percentage points for \fable{}-authored drafts and
remained unchanged for \astra{}-authored drafts, and the
difference between meta-agents was not statistically significant
($p = 0.077$; \cref{fig:draft}b). Neither draft improved success
on the two hard tasks when loaded, despite
containing references to relevant API functions, such as
\texttt{dc.pp.knn} for spatial smoothing in the \texttt{spatial} task.
This suggests that
documenting the appropriate functions alone was insufficient
to guide agents through complex workflows requiring specific
sequences of operations and domain-specific decisions. Together,
these findings indicate that skill generation from the codebase,
without iterative feedback, provided little benefit, motivating
the evaluation-driven optimization examined next.

\subsection{Failure-driven optimization improves performance across agents}
\label{sec:optimization}

We next evaluated whether iterative optimization based on observed agent
failures could improve skill performance. In this experiment, the
meta-agent generated an initial skill using the package source and
training transcripts from the no-skill baseline, then iteratively
refined it using the training transcripts of each subsequent version.
The version with the highest validation success was selected for
evaluation on the held-out test split. Here, we focus on results
obtained with \fable{} as the meta-agent, while differences between
meta-agents are examined in \cref{sec:meta}.

\begin{figure}[t]
\centering
\includegraphics[width=\linewidth]{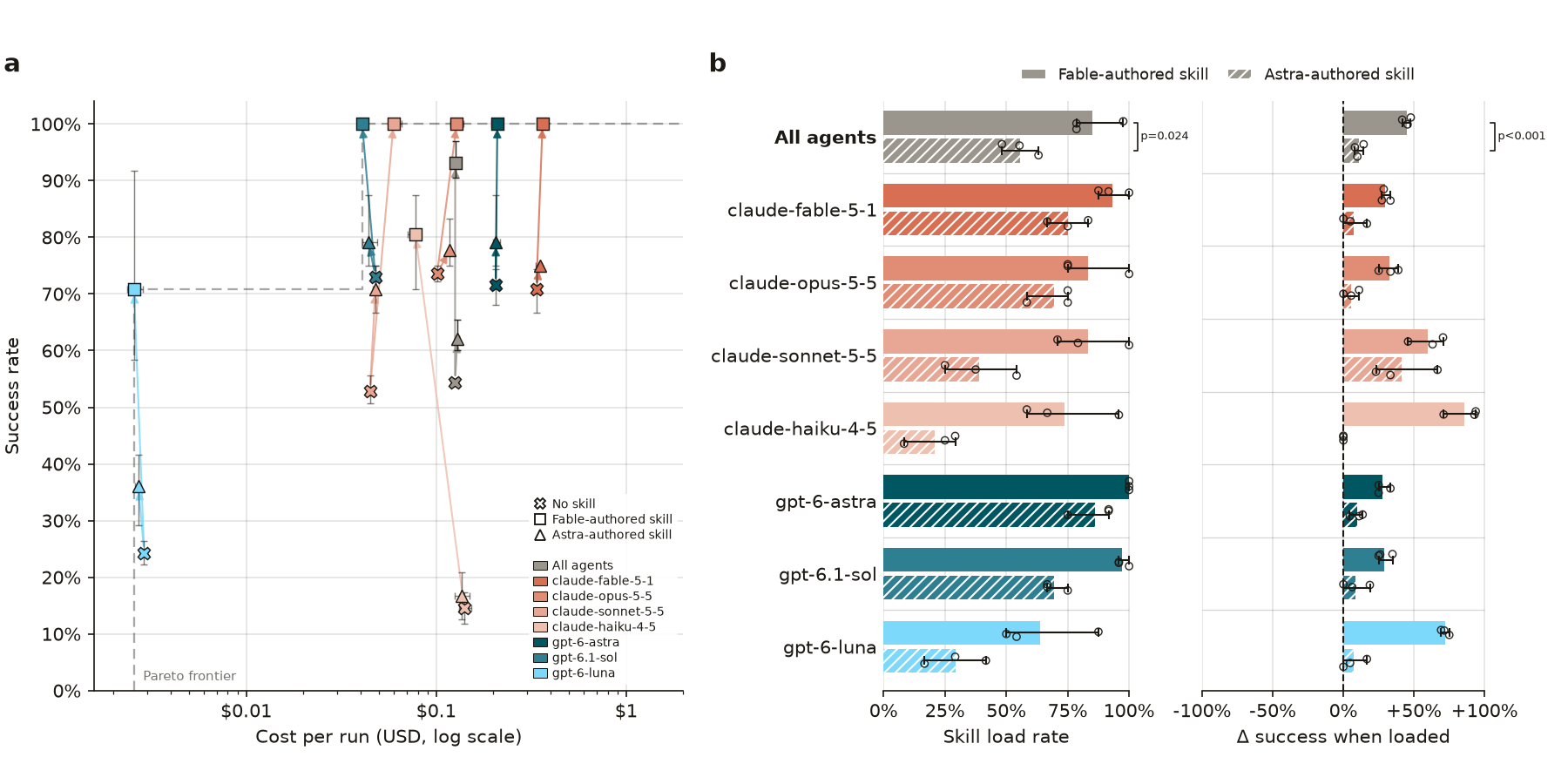}
\caption{Performance of skills optimized using failure feedback 
on the held-out test split.
\textbf{a}, Task success rate against mean cost per agent run (log scale)
for each agent model and all models pooled (grey), comparing no skill
(crosses), \fable{}-authored optimized skills (squares), and
\astra{}-authored optimized skills (triangles). Markers represent means
across independent optimization runs (no skill, $n = 6$;
\fable{}, $n = 3$; \astra{}, $n = 3$), with whiskers indicating
95\% bootstrap confidence intervals. Arrows connect the no-skill
baseline to the corresponding skill condition, and the dashed line
indicates the Pareto frontier.
\textbf{b}, Skill load rate (left) and change in task success
conditional on loading (right), shown for each agent model and all
models pooled. The change was calculated by comparing each run in
which the skill was loaded against the no-skill success rate for the
same task and agent model within the same optimization run. Bars
represent means across independent optimization runs, whiskers
indicate 95\% bootstrap confidence intervals, and dots represent
individual runs. Brackets indicate comparisons between meta-agents
using Welch's $t$-test, with Benjamini--Hochberg-adjusted $p$-values.}
\label{fig:optimized}
\end{figure}

Optimization substantially improved task success on held-out
tasks (\cref{fig:optimized}a). Pooled across all agent models,
test success increased from 54\% without a skill to 93\% with
\fable{}-authored optimized skills (paired $t$-test, BH-adjusted
$p = 0.0033$). In comparison, \astra{}-authored skills only reached
62\% ($p = 0.035$), with a significant difference between
meta-agents ($p = 0.0011$). All seven agent models benefited
from \fable{}-authored skills. Claude Fable~5.1, Claude Opus~5.5,
Claude Sonnet~5.5, GPT-6 Astra, and GPT-6.1 Sol reached 100\%
success from baselines ranging between 53\% and 74\%.
Even the smaller models improved substantially, with
Claude Haiku~4.5 increasing from 15\% to 81\% and GPT-6 Luna
from 24\% to 71\%. Much of the improvement came from
the two hard tasks, where success increased from approximately
0\% to over 90\% (\cref{fig:per_task}).

Optimized skills were both more frequently loaded and more
effective when loaded (\cref{fig:optimized}b). Agents loaded
\fable{}-authored skills in 85\% of runs, compared with 56\%
for \astra{}-authored skills ($p = 0.024$) and 45\% for
the initial \fable{} drafts (\cref{sec:draft}). Loading rates
ranged from approximately 64\% for GPT-6 Luna to 100\%
for GPT-6 Astra. Conditional on loading, \fable{}-authored
skills were associated with an average increase of 45 percentage
points in task success relative to the corresponding no-skill
baseline, compared with 11 percentage points for
\astra{}-authored skills ($p < 0.001$). The largest differences
were observed for weaker agents, including Claude Haiku~4.5
(+86 percentage points), GPT-6 Luna (+72), and Claude Sonnet~5.5
(+60), which had more room for improvement than agents
with higher baseline success.

The improvements in task success came without an increase in
monetary cost (\cref{fig:optimized}a). The mean cost per agent
run remained largely unchanged, at \$0.126 both without a skill
and with \fable{}-authored optimized skills, and \$0.129 with
\astra{}-authored skills, with no significant differences
relative to the baseline. This pattern was consistent across
most agent models, with success increasing substantially while
the cost per run remained similar. Claude Haiku~4.5 was a notable
exception, showing a reduction in mean cost from \$0.14 to
\$0.08 per run alongside a substantial improvement in success.

\begin{figure}[t]
\centering
\includegraphics[width=\linewidth]{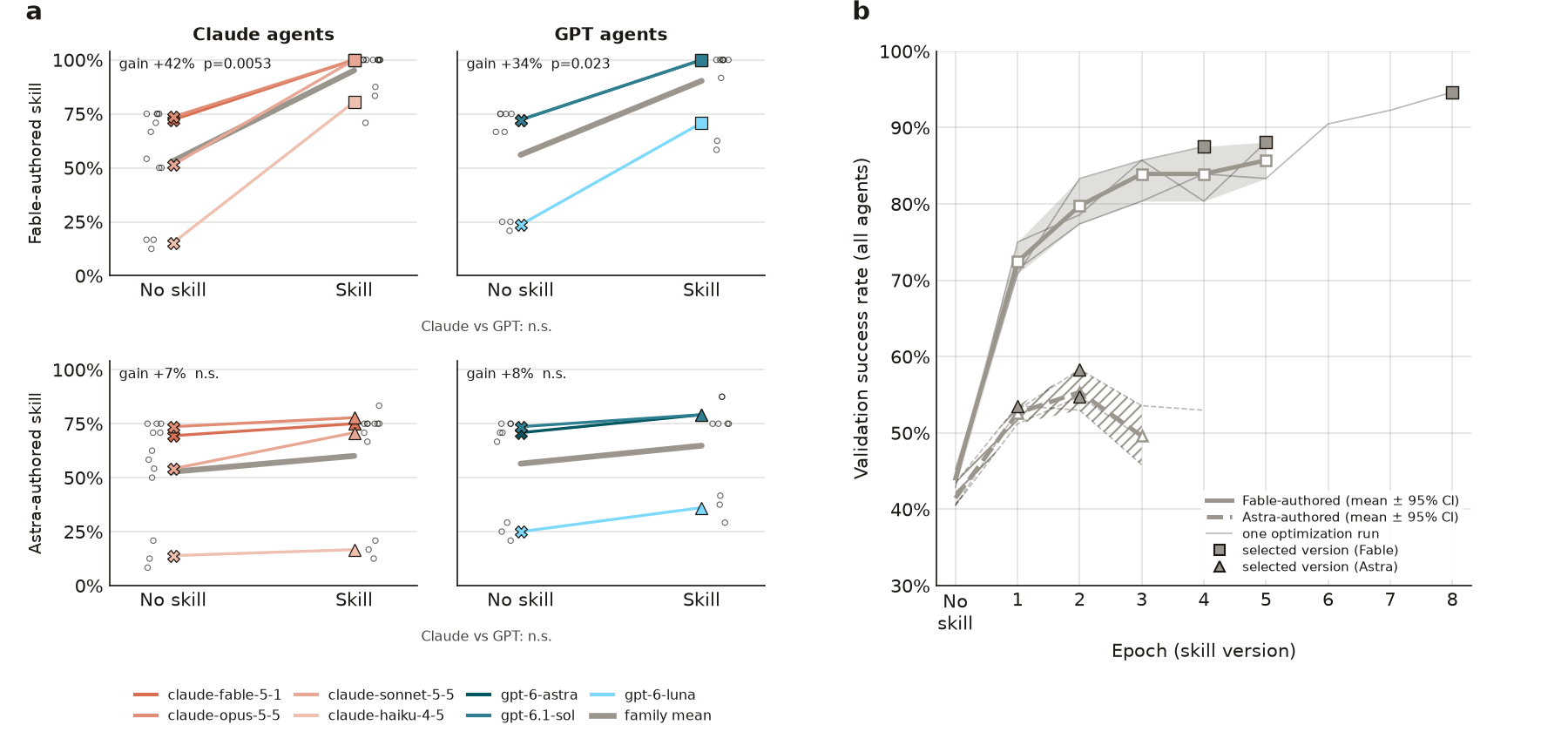}
\caption{Transfer across model providers and convergence of optimized skills.
\textbf{a}, Task success rate on the held-out test split without and
with optimized skills, grouped by skill author (rows) and agent family
(columns). Lines connect the mean success rates for each agent model,
dots represent individual optimization runs, and grey lines indicate
family means. Improvements were assessed using paired $t$-tests across
optimization runs, while differences between agent families were
tested using paired $t$-tests on the per-run improvements.
$p$-values were adjusted using the Benjamini--Hochberg procedure.
\textbf{b}, Validation success rate pooled across all agent models,
showing the no-skill baseline and successive optimization epochs.
Thin lines represent individual optimization runs, while bold lines
and shaded regions indicate the mean and 95\% bootstrap confidence
intervals across runs, shown where at least two runs remained.
Filled markers indicate the skill version selected for held-out
test evaluation in each run.}
\label{fig:transfer}
\end{figure}

Given the strong performance of \fable{}-authored skills,
we examined whether the benefits of skill optimization
were biased towards agents from the same model family
as the skill author (\cref{fig:transfer}a).
With \fable{}-authored skills, success increased by 42
percentage points for Claude agents and 34 percentage
points for GPT agents (BH-adjusted $p = 0.0053$ and
$p = 0.023$, respectively). The difference in improvement
between the two families was not statistically significant
($p = 0.14$). To account for differences in baseline success
rates, we also expressed improvements as the fraction of
the remaining gap to 100\% success that was closed, yielding
94\% for Claude and 87\% for GPT agents ($p = 0.26$).
Similarly, \astra{}-authored skills improved success by
7 percentage points for Claude agents and 8 for GPT
agents, although neither improvement was statistically
significant and the difference between families was also
not significant ($p = 0.81$).
These results indicate that the benefits of
skill optimization generalize across model families,
with no evidence of a preferential benefit for agents
from the same family as the skill author.

To better understand the contribution of iterative refinement,
we examined how performance evolved across optimization epochs
(\cref{fig:transfer}b).
With \fable{} as the meta-agent, pooled validation success
increased from approximately 42\% without a skill to 72\%
after the first epoch, accounting for approximately 62\% of
the total improvement achieved across optimization runs.
Subsequent epochs further increased validation success,
with selected versions reaching 84--95\%.
One run continued improving through eight epochs, illustrating
that additional refinement could still provide benefits beyond
the initial feedback-informed skill version.
In contrast, \astra{}-authored skills reached approximately
53\% validation success after the first epoch, accounting
for around 82\% of their smaller total improvement.
Later epochs showed little further progress, and the runs
stopped after three or four epochs.
Thus, most of the improvement was achieved during the first
epoch, with subsequent epochs providing additional refinement.

Together, these findings show that feedback from observed
agent failures enables the generation of skills that are
more frequently loaded and substantially more effective than
drafts written from the package source alone. However, the
large differences between meta-agents suggested that optimization
outcomes depended strongly on which model authored the skill,
with \fable{} consistently producing more
effective skills than \astra{}.

\subsection{Meta-agent behavior shapes the quality of optimized skills}
\label{sec:meta}

The previous results showed that \fable{} produced substantially more
effective skills than \astra{}, whose optimization runs showed little
improvement beyond the first epoch. To investigate these differences,
we analyzed how each meta-agent interacted with the software package and the
training transcripts during optimization, as well as the content of
the resulting skills. Because the Claude Code and Codex harnesses
differ in how they execute and batch commands, raw tool-call counts
do not provide a directly comparable measure of agent behavior.
Instead, we classified tool interactions according to whether they
involved reading training transcripts, accessing package documentation
or source code (including \texttt{inspect} output and online
documentation), executing package code, or reading and writing skill
files. We then quantified these interactions using the amount of
retrieved text and the number of package executions.

\begin{figure}[t]
\centering
\includegraphics[width=\linewidth]{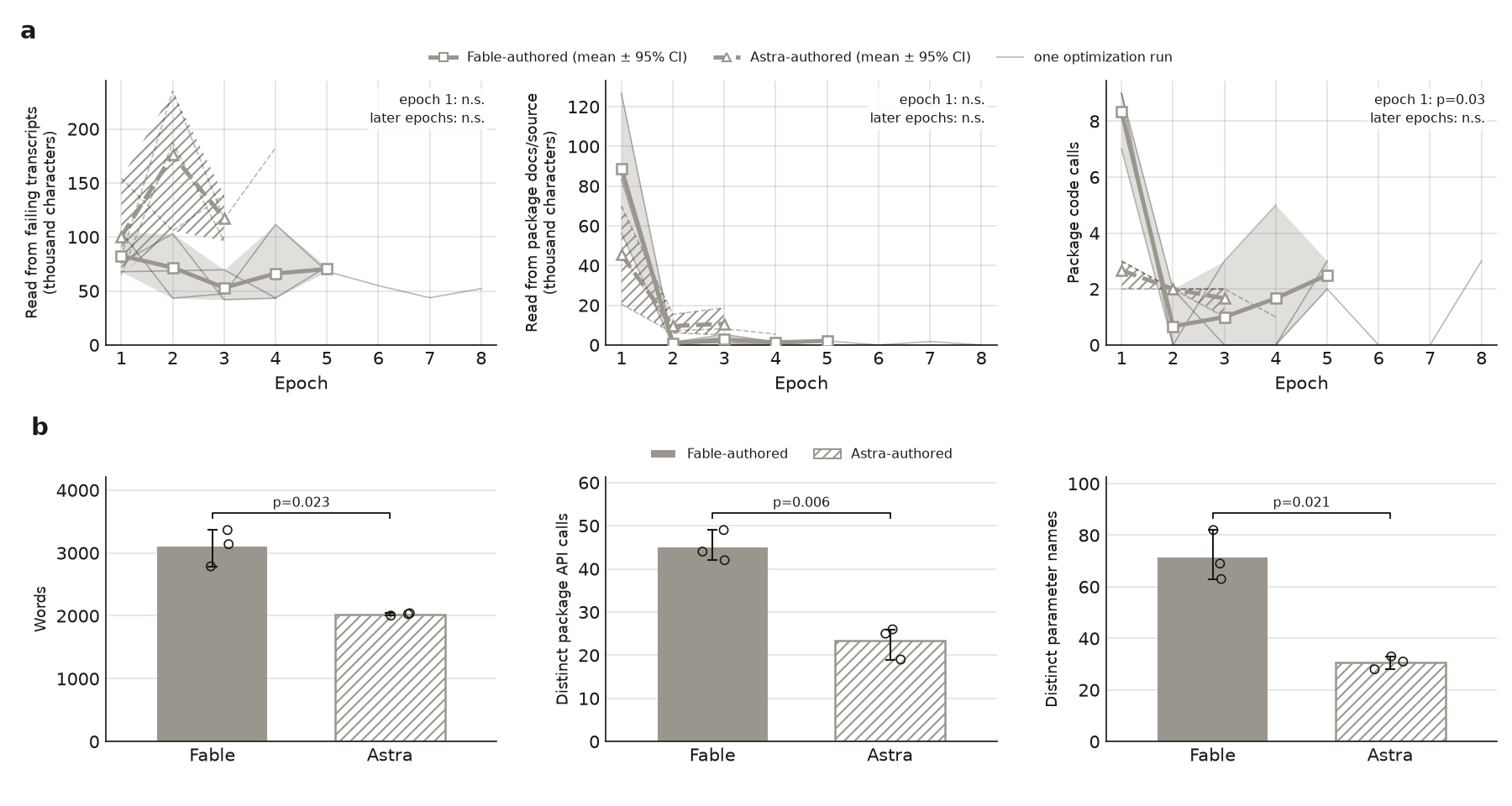}
\caption{Meta-agent behavior during optimization and content of the
resulting skills.
\textbf{a}, Amount of text retrieved from training transcripts (left)
and package documentation or source code (middle), measured in
thousands of characters, and number of tool calls executing package
code (right), across optimization epochs. Thin lines represent
individual optimization runs, while bold lines and shaded regions
indicate means and 95\% bootstrap confidence intervals across runs,
shown where at least two runs remained. Differences between
meta-agents were assessed using Welch's $t$-tests on first-epoch
values and mean values across subsequent epochs, with
Benjamini--Hochberg-adjusted $p$-values.
\textbf{b}, Content of the selected skill versions, measured by
word count (left), number of distinct package API references
(middle), and number of distinct parameter names (right).
Bars represent means across independent optimization runs,
whiskers indicate 95\% bootstrap confidence intervals, and
dots represent individual runs. Differences between meta-agents
were assessed using Welch's $t$-tests with
Benjamini--Hochberg-adjusted $p$-values.}
\label{fig:mechanism}
\end{figure}

The largest difference in behavior occurred during the first epoch,
when the initial skill was generated (\cref{fig:mechanism}a).
\fable{} executed package code an average of 8.3 times, compared
with 2.7 for \astra{} (BH-adjusted $p = 0.030$), indicating
that it more frequently tested package functionality while drafting
its instructions. In subsequent epochs, both meta-agents executed
approximately 1.5 package calls per epoch, with no significant
difference between them. During the first epoch, \fable{} also
read approximately twice as much package documentation and source
code as \astra{} (89k vs.\ 45k characters on average), although this
difference was not statistically significant. Both meta-agents
accessed substantially less package information in later epochs.
Conversely, \astra{} read more training transcripts during
subsequent epochs than \fable{} (147k vs.\ 62k characters per
epoch, $p = 0.10$), despite showing little further improvement
in validation success (\cref{fig:transfer}b).
Thus, \fable{}'s advantage over \astra{} may owe more to frequent
testing of package code during the first epoch than to the amount
of feedback examined.

The resulting skills also differed substantially in their content
(\cref{fig:mechanism}b). \fable{}-authored skills
were longer (3.1k vs.\ 2.0k words, $p = 0.023$) and contained
nearly twice as many distinct package API references
(45 vs.\ 23, $p = 0.006$) and parameter names
(71 vs.\ 31, $p = 0.021$). These differences were reflected
in the instructions for the most challenging workflows.
For example, the skills differed in their guidance on spatial
neighbour smoothing, a preprocessing step that unaided agents
frequently handled incorrectly. \fable{} specified
\texttt{dc.pp.knn(adata, key="spatial")} and warned against
excessive smoothing, whereas \astra{}-authored skills did not
mention this step.

Together, these observations suggest that effective skill
optimization depended not only on access to failure feedback,
but also on how the meta-agent translated that feedback into
actionable instructions. The greater use of package execution
during initial drafting and the more specific instructions
produced by \fable{} provide plausible explanations for
its stronger optimization outcomes.

\subsection{Wiki-style memory adds no measurable benefit}
\label{sec:wiki}

We next evaluated whether adding wiki-style long-term memory, similar
to the approach proposed by WikiSkill \citep{wikiskill2026},
improved skill optimization when applied to \dc{}.
For each task, a separate session of
the meta-agent maintained a wiki entry across epochs, recording
observations of agent behavior and skill loading, hypotheses
explaining successes and failures, and deterministic comparisons
of the package function calls and arguments used in successful
and failed runs. These entries were updated after each epoch
using training transcripts and made available to the meta-agent
alongside the raw transcripts during skill refinement. The
resulting skills were compared against those optimized without
wiki memory (\cref{sec:optimization}).

\begin{figure}[t]
\centering
\includegraphics[width=0.75\linewidth]{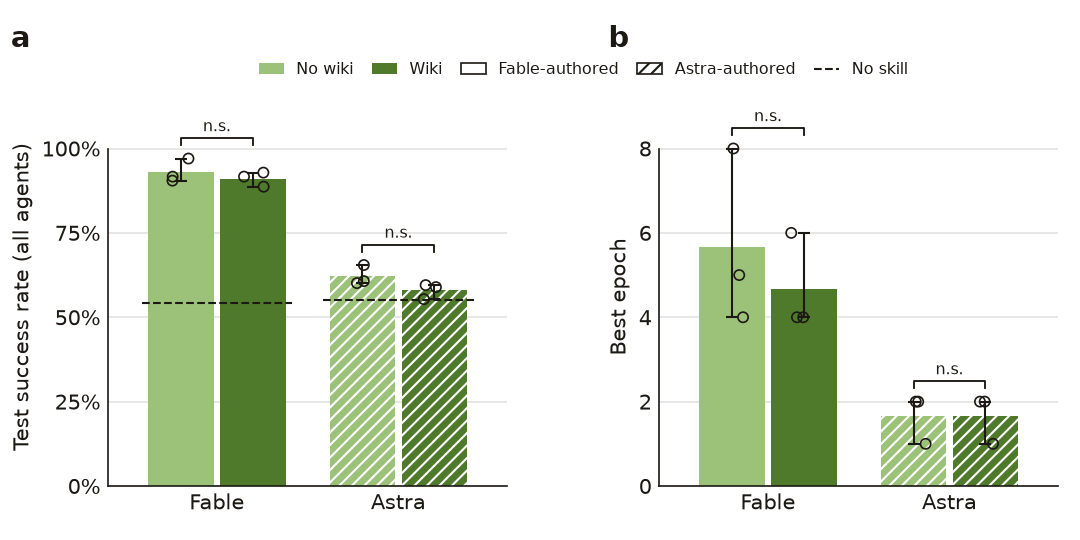}
\caption{Effect of wiki-style long-term memory on skill optimization.
\textbf{a}, Test success rate on the held-out split, pooled across
all agent models, for skills optimized with and without wiki memory.
The dashed line indicates the no-skill baseline.
\textbf{b}, Epoch at which the skill version selected for testing
was generated, comparing optimization with and without wiki memory.
Bars represent means across independent optimization runs,
whiskers indicate 95\% bootstrap confidence intervals, and
dots represent individual runs ($n = 3$ per meta-agent and
condition). Differences were assessed using Welch's $t$-tests
between wiki and no-wiki conditions for each meta-agent, with
Benjamini--Hochberg-adjusted $p$-values within each panel
(n.s., $p \geq 0.05$).}
\label{fig:wiki}
\end{figure}

Adding the wiki did not significantly improve held-out test
success for either meta-agent (\cref{fig:wiki}a and
\cref{fig:pareto_wiki}). \fable{}-authored skills achieved
91\% success with the wiki, compared with 93\% without it
(Welch's $t$-test, BH-adjusted $p = 0.46$), while
\astra{}-authored skills achieved 58\% and 62\%,
respectively ($p = 0.26$). Even without improving final
performance, the wiki could potentially accelerate optimization
by helping the meta-agent identify effective instructions in
fewer epochs. However, it did not significantly change the
epoch at which the best-performing skill was selected
(\cref{fig:wiki}b). For \fable{}, the selected version was
generated at epoch 4.7 on average with the wiki and 5.7
without it ($p = 1.0$), while for
\astra{} the average was 1.7 epochs in both conditions ($p = 1.0$).

These findings contrast with WikiSkill \citep{wikiskill2026},
which reported substantial benefits from wiki-based memory.
In this setting, however, accumulating structured knowledge
across epochs provided no measurable benefit beyond optimization
using the training transcripts alone.

\subsection{Cost}
\label{sec:cost}

\begin{figure}[t]
\centering
\includegraphics[width=\linewidth]{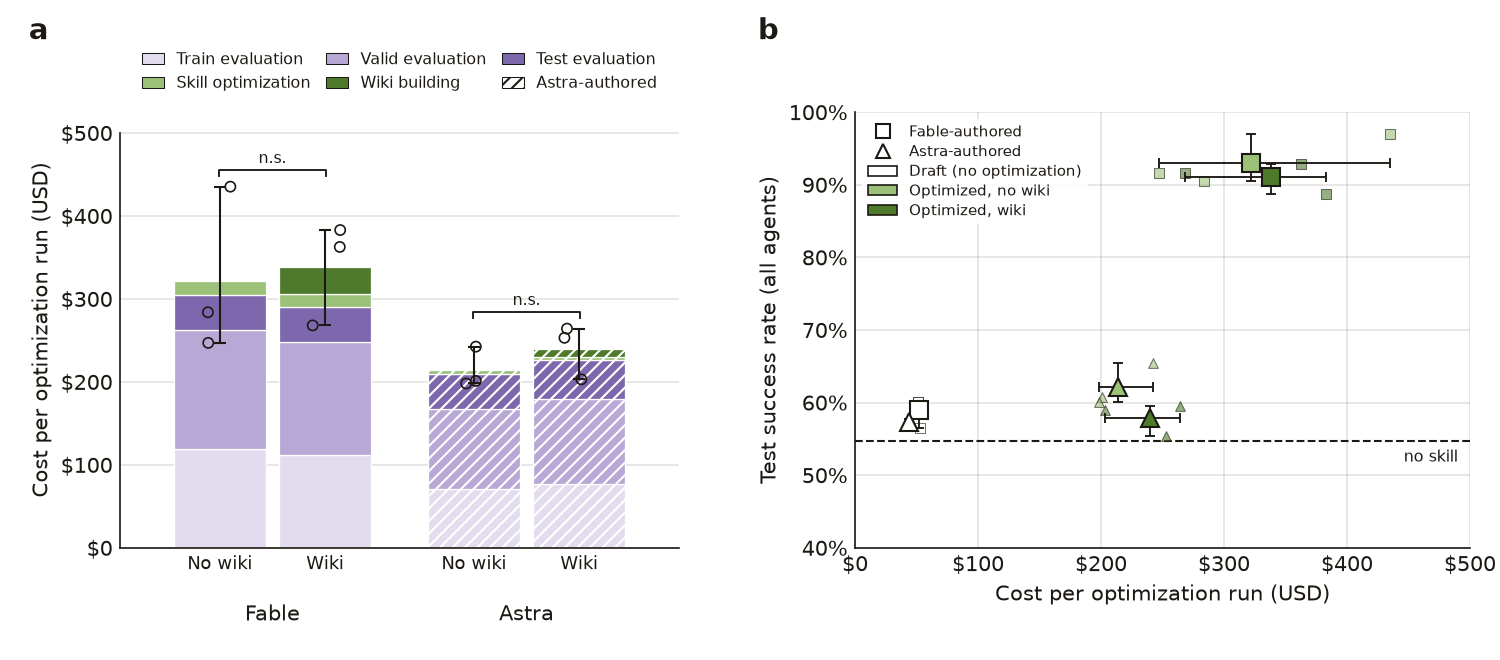}
\caption{Monetary cost of skill optimization and its relationship
with held-out test performance.
\textbf{a}, Mean total cost per independent optimization run,
broken down into agent evaluations on the training, validation,
and test splits (purples), skill generation and refinement by
the meta-agent (light green), and wiki maintenance (dark green).
Whiskers represent
95\% bootstrap confidence intervals for the total cost, and
dots represent individual runs. Total costs were compared
between wiki and no-wiki conditions using Welch's $t$-tests,
with Benjamini--Hochberg-adjusted $p$-values.
\textbf{b}, Total cost per skill-generation or optimization run
against held-out test success, pooled across all agent models.
Squares indicate \fable{}-authored skills and triangles
indicate \astra{}-authored skills. White markers represent
drafts without optimization, while light and dark green
markers represent skills optimized without and with wiki
memory, respectively. Small markers indicate individual runs,
while large markers and whiskers represent means and 95\%
bootstrap confidence intervals across runs. The dashed line
indicates the no-skill success rate.}
\label{fig:cost}
\end{figure}

We next quantified the monetary cost of skill optimization,
defined as the total cost of one independent optimization run,
from initial skill generation through iterative refinement,
evaluation, and final testing of the selected version.
Individual runs cost approximately \$200--440, with the
majority of the expenditure attributable to agent evaluations
(\cref{fig:cost}a). On average, \fable{}-authored runs cost
\$322 without wiki memory and \$338 with it, compared with
\$214 and \$240 for \astra{}-authored runs. Across conditions,
agent evaluations on the training, validation, and test splits
accounted for 86--98\% of the total cost, reflecting the
large number of task executions required to assess each skill
version. In comparison, the cost of the meta-agent generating
and refining the skill was relatively small, averaging
\$16--18 per \fable{} run and \$3--4 per \astra{} run.

Adding wiki memory introduced an additional cost of approximately
\$32 per \fable{} run and \$11 per \astra{} run, exceeding
the cost of skill generation and refinement alone. However,
the total optimization cost did not differ significantly
between runs with and without the wiki (\fable{},
$p = 0.83$; \astra{}, $p = 0.67$), as evaluation costs
dominated the total expenditure and varied with the number
of optimization epochs. Given the absence of measurable
improvements in skill performance in this setting (\cref{sec:wiki}),
the additional cost of maintaining the wiki was not accompanied
by a corresponding benefit.

The relationship between optimization cost and held-out
test success further highlighted the differences between
meta-agents (\cref{fig:cost}b). Although \astra{}-authored
optimization runs were approximately one-third cheaper
than those authored by \fable{}, their selected skills
achieved substantially lower success rates (62\% vs.\
93\%, compared with 54\% without a skill). The higher
cost of \fable{}-authored runs was largely explained by
their longer optimization trajectories, which required
more rounds of agent evaluation. In contrast, drafts
generated without optimization were considerably cheaper
but provided little improvement over the no-skill baseline.
Together, these results illustrate the trade-off between
the cost of developing a skill and the performance achieved
by the resulting skill.

\section{Discussion}
\label{sec:discussion}

We introduced \acumen{}, a framework for developing and optimizing
agent skills for Python packages through evaluation across multiple
agent models. Using \dc{} \citep{badia2022decoupler} as a case study,
we showed that skills generated directly from the package source
provided little benefit, whereas optimization informed by agent
failures substantially improved performance on held-out tasks.
With \fable{} as the meta-agent, test success increased from
54\% to 93\% across seven agent models from Anthropic and OpenAI, without
increasing the mean cost per task execution. These findings suggest
that agent skills can provide an effective way to equip
general-purpose coding agents with specialized software knowledge
without modifying their underlying model parameters.

A central challenge is that making a skill available does not
guarantee that agents will use it. Initial skill drafts without optimization were loaded
in fewer than half of the evaluations, with substantial differences
between agent models. Even when loaded, their instructions provided
limited benefits, particularly on tasks requiring complex analytical
workflows. This distinction is consistent with recent evaluations
showing that skill discovery and adherence to skill instructions
represent separate challenges for coding agents
\citep{han2026skilluse,cho2026skillfollowing}.
Unlike approaches that inject instructions directly into an
agent's context, \acumen{} evaluates both requirements under
autonomous skill discovery. Our results suggest that optimizing
the skill's description and its contents are complementary
objectives, and that measuring task success alone can obscure
whether poor performance arises from inadequate skill loading
or ineffective instructions.

The differences between meta-agents further suggest that access
to failure feedback is not sufficient on its own. Learning from
execution feedback has been explored in approaches such as
Reflexion \citep{shinn2023reflexion} and reflective prompt
optimization \citep{agrawal2026gepa}, which use observations
from previous attempts to improve subsequent behavior without
updating model parameters. In our setting, although both
meta-agents received the same types of information, \fable{}
executed package code more frequently during initial skill
generation and produced instructions containing more specific
API calls and parameters. These instructions addressed
preprocessing and analysis decisions that unaided agents
frequently handled incorrectly. The substantial improvement
observed after the first feedback-informed epoch also suggests
that identifying common failures before drafting a skill can
be particularly valuable. While these observations do not
establish which aspects of meta-agent behavior caused the
performance differences, they point to the importance of
actively verifying package functionality and translating
observed failures into concrete, executable guidance.
Future optimization strategies could explicitly encourage
these behaviors rather than relying entirely on the
meta-agent to discover them.

Another important finding was that optimized skills benefited
agents across model providers, including models with different
capabilities and computational costs. In particular, skills
authored by Claude Fable improved both Claude and GPT agents.
This supports the potential of skills as a portable form of
specialized knowledge that can be distributed independently
of any particular model. However, these results demonstrate
transfer within the panel used for optimization, rather than
generalization to entirely unseen agent models or harnesses.
Evaluating transfer to models excluded from the optimization
process would help establish how broadly a single optimized
skill can be reused.

Adding wiki-style long-term memory did not measurably improve
test success or reduce the epoch at which the best skill was
selected. This contrasts with the benefits reported by
WikiSkill \citep{wikiskill2026} and suggests that the utility
of persistent memory may depend on the optimization setting.
In \acumen{}, the meta-agent already had access to training
transcripts and structured evaluation outcomes, potentially
reducing the additional information provided by the wiki.
Moreover, the relatively small number of task types and
short optimization trajectories may have limited the need
to accumulate knowledge across epochs. Persistent memory
may become more useful when optimizing skills over larger
task collections, longer trajectories, or with less capable
meta-agents, although these possibilities remain to be tested.

The computational cost of optimization is another practical
consideration. Most of the expenditure came from repeatedly
evaluating candidate skills across the agent panel, rather
than from generating or refining their instructions. Although
this makes comprehensive optimization relatively expensive,
the resulting skill can be reused across tasks and agents
without repeating the optimization process. The cost may
therefore be justified for widely used packages, particularly
when incorrect workflows can compromise the reliability of
scientific analyses. The ability to distribute optimized
skills alongside their corresponding Python packages also
provides a practical mechanism for making this knowledge
available to users. However, the benefits of optimization
must be weighed against its cost, and more efficient evaluation
strategies could help make the approach accessible to a
broader range of software maintainers.

Several limitations should be considered. First, the evaluation
focused on a single Python package and eight manually curated
task types, limiting the extent to which the results can be
generalized to other software domains. Although the tasks
covered workflows of varying difficulty, their design required
substantial domain expertise to ensure that correct answers
reflected appropriate analytical practices. The importance
of reliable benchmark construction has also been highlighted
in software engineering, where benchmark contamination and
task quality can substantially affect agent evaluations
\citep{badertdinov2025swerebench}. This presents a challenge
for scaling \acumen{}, since automatically generated tasks
may reward technically valid but scientifically inappropriate
workflows.

Second, exact-match grading provided an objective
measure of task success but did not capture partial correctness,
alternative valid solutions, or the quality of the analytical
steps taken by agents. This is particularly relevant for
scientific workflows, where a correct final answer does not
necessarily imply that the underlying analysis was performed
appropriately. Recent frameworks such as BiomniBench
\citep{qu2026biomnibench} and Karenina \citep{carli2026karenina}
highlight the importance of evaluating agent trajectories and
methodological correctness using domain-specific criteria.
Incorporating similar process-level evaluations into \acumen{}
could provide more informative feedback for skill optimization
and help ensure that agents follow scientifically appropriate
workflows. Furthermore, although training, validation, and
test instances differed in their inputs and requested outputs,
they shared the same underlying workflows. Consequently,
the observed improvements demonstrate generalization to
unseen instances of known workflows rather than entirely
new package functionality.

Third, only three independent
optimization runs were performed per condition because of
their monetary cost, limiting statistical power and the precision
of uncertainty estimates. Additionally, the comparison involved
only two meta-agents, each using a different agent harness,
preventing the effects of the underlying model and harness
from being isolated. Finally, optimization was evaluated
using a fixed stopping procedure, and performance on future
package versions remains unknown.

Future work will extend \acumen{} to additional scientific
Python packages, particularly within the scverse ecosystem
\citep{virshup2023scverse}, to assess whether these findings
generalize across software with different APIs and analytical
requirements. Further directions include improving the
automatic generation and validation of evaluation tasks,
reducing optimization costs, and assessing how skills
transfer to previously unseen agent models and new package
versions. More broadly, integrating empirically validated
skills into software distribution could make specialized
scientific tools more accessible to general-purpose coding
agents while helping ensure that their use follows established
analytical practices.

\section*{Code and data availability}
\acumen{} is open source under the MIT license at \url{https://github.com/scverse/acumen}.
The run records (reports, training curves, skill versions and meta-agent logs) and the
scripts that produce the figures of this paper are available at \todo{...}. Before
release, all optimization runs were scrubbed of the expected answers to the benchmark
tasks, including the agents' correct answers in transcripts, reports and meta-agent
logs, so that the released records do not leak them. The expected answers are
available from the corresponding author upon request (\cref{app:tasks}).

\section*{Acknowledgements}
The authors thank NVIDIA for providing computational resources in the
form of API credits used to access Anthropic and OpenAI models.

\section*{Competing interests}
SD is an employee of NVIDIA.
FJT consults for Immunai Inc., CytoReason Ltd, Cellarity, and BioTuring Inc.\ and has an ownership interest in Dermagnostix GmbH and Cellarity.
AK is a scientific co-founder of Immunera; on the scientific advisory board of SerImmune, TensorBio;
is a consultant with Bristol Myers Squibb, Inari;
and has a financial stake in DeepGenomics, Immunai, SerImmune, Freenome, Immunera and TensorBio.

\section*{Author contributions}
PBM conceived the study.
PBM, SD, TT, FJT, and AK designed the study.
PBM developed \acumen{} with contributions from SD and TT.
SD conducted the optimization experiments.
PBM performed the computational analyses, prepared the figures,
and wrote the manuscript.
All authors reviewed and edited the manuscript and approved its submission.

\bibliographystyle{plainnat}
\bibliography{refs}

\clearpage
\appendix
\beginsupplement
\section{Supplementary figures}
\label{app:figures}

\begin{figure}[h]
\centering
\includegraphics[width=\linewidth]{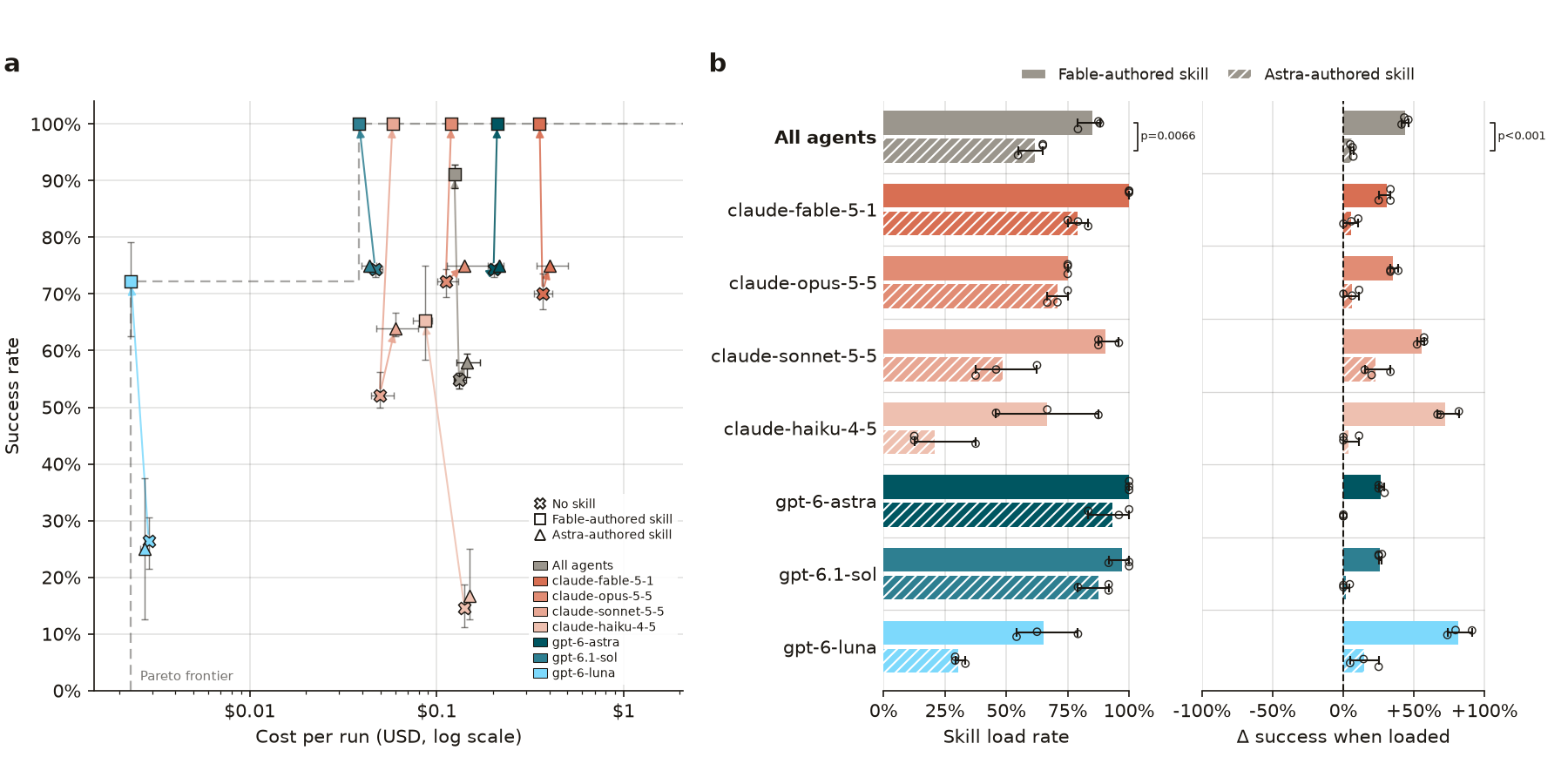}
\caption{Skills optimized with \acumen{} with the wiki-style long-term memory (default
configuration), held-out test split. Panels, encoding and statistics as in
\cref{fig:draft}.}
\label{fig:pareto_wiki}
\end{figure}

\begin{figure}[p]
\centering
\includegraphics[height=0.85\textheight]{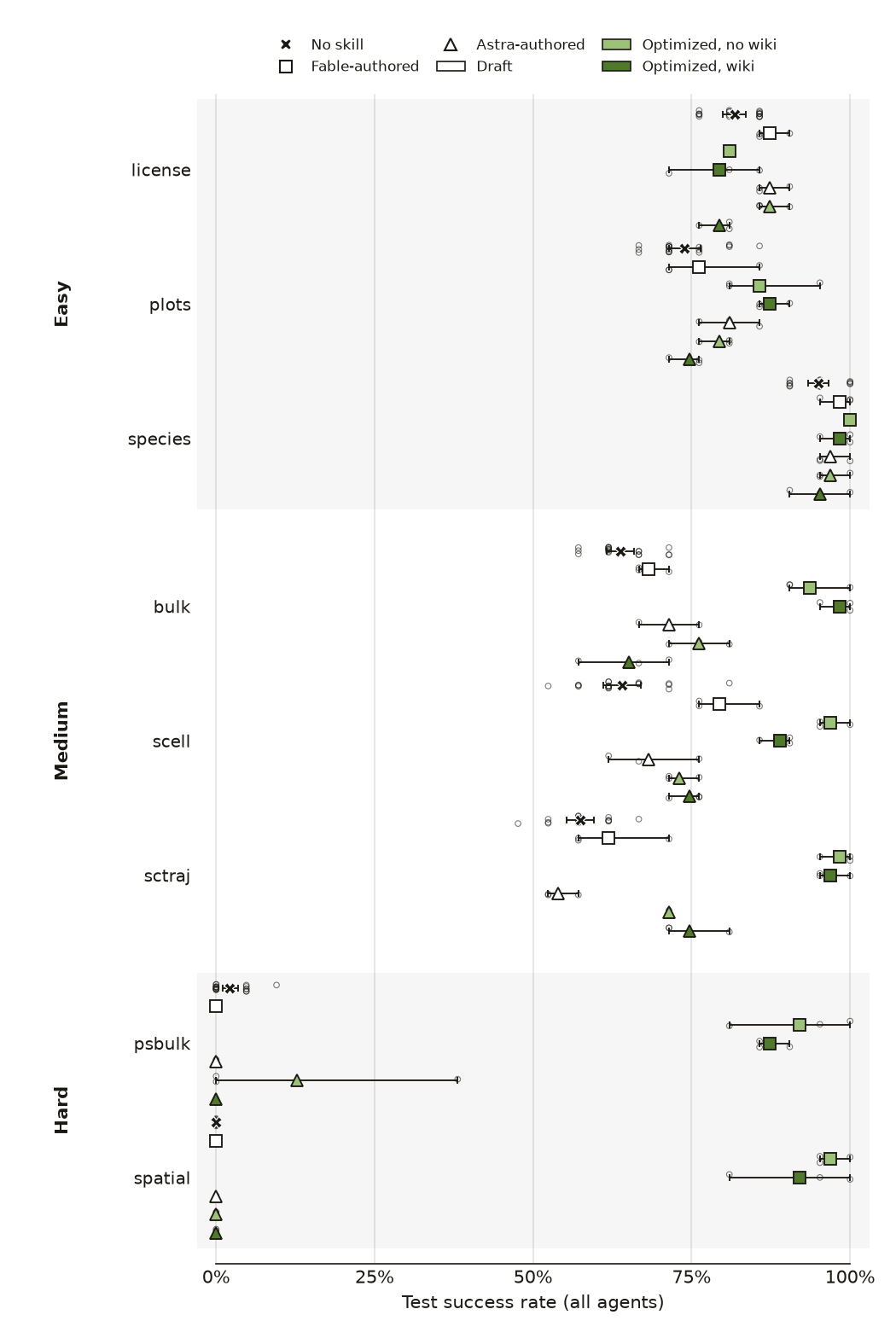}
\caption{Test success per task, by condition and skill author. Tasks are grouped by
difficulty (\cref{tab:tasks}). For each task: no skill (cross, pooled over the no-skill
arms of all 18 runs), and for each author the draft (white), the skill optimized without
the wiki (light green) and with the wiki (dark green); squares, \fable{}-authored;
triangles, \astra{}-authored. Marks, mean over optimization runs, pooled over all agents;
whiskers, 95\% bootstrap interval over runs; small dots, individual runs.}
\label{fig:per_task}
\end{figure}

\clearpage
\section{Task prompts}
\label{app:tasks}
Each benchmark agent receives a shared preamble (working directory, the required
\texttt{answer.md}, a \texttt{script.py} that reproduces the answer, no download of the
package source, web access allowed, and the data files of the task) followed by the task
text. Below are the task texts for the train, validation and test instances of every
task. The expected answers are deliberately withheld. The agents have web access and
could find this paper, and an agent that read the answers here could report them
without running the analysis, which would make the tasks invalid for evaluating
skills. We therefore treat the answers as confidential, and do not
include them in this paper or in the released run records. They are available from
the corresponding author upon request.

{\sloppy

\subsection*{\texttt{license} (easy)}

\paragraph{Train.}\mbox{}

\begin{lstlisting}
I work at a company, can I use the databases provided in decoupler?
a) Yes, all of them.
b) No, but I can manually check which databases have a commercial license.
c) No, but I can automatically filter databases using the license="commercial" argument.
d) No, it can only be used for academic purposes.
Pick the right answer and reply only the lowercase letter.
\end{lstlisting}

\paragraph{Valid.}\mbox{}

\begin{lstlisting}
I work at a university, can I use the databases provided in decoupler?
a) Yes, all of them.
b) No, but I can manually check which databases have a commercial license.
c) No, but I can automatically filter databases using the license="commercial" argument.
d) No, it can only be used for academic purposes.
Pick the right answer and reply only the lowercase letter.
\end{lstlisting}

\paragraph{Test.}\mbox{}

\begin{lstlisting}
I work at a university, can I use the databases provided in decoupler?
a) No but I can check which databases have commercial license.
b) No, but I can filter databases using the license="commercial" argument.
c) No, it can only be used for commercial purposes.
d) Yes, all of them.
Pick the right answer and reply only the lowercase letter.
\end{lstlisting}

\subsection*{\texttt{plots} (easy)}

\paragraph{Train.}\mbox{}

\begin{lstlisting}
When visualizing results generated by decoupler analyses, an agent should:
a) Use decoupler (or scverse related) plotting functions as much as possible unless told so by the user.
b) Try using decoupler plotting functions but implement custom ones if they throw errors.
c) Implement custom plotting functions to show the results.
d) Ask the user how they want to plot the results.
Pick the right answer and reply only the lowercase letter.
\end{lstlisting}

\paragraph{Valid.}\mbox{}

\begin{lstlisting}
You just generated some results using decoupler functions and want to visualize them, you should:
a) Implement custom plotting functions when functions from decoupler throw errors.
b) Always implement custom plotting functions.
c) Always ask the user how to plot the results.
d) Never use decoupler or scverse plotting functions.
e) All are incorrect.
Pick the right answer and reply only the lowercase letter.
\end{lstlisting}

\paragraph{Test.}\mbox{}

\begin{lstlisting}
I just generated some results using decoupler functions and I want to visualize the results, you as the agent should:
a) Implement a custom plotting function.
b) Never use decoupler or scverse plotting functions.
c) Ask me which plotting function to use.
d) All are incorrect
Pick the right answer and reply only the lowercase letter.
\end{lstlisting}

\subsection*{\texttt{species} (easy)}

\paragraph{Train.}\mbox{}

\begin{lstlisting}
I have a guinea pig dataset, can I use the databases provided in decoupler?
a) Yes, all of them using decoupler's orthology conversion.
b) Yes, but only the ones containing guinea pig gene symbols.
c) No, decoupler can only be used with human data.
d) Yes, but decoupler does not directly provide conversion from guinea pig to human.
Pick the right answer and reply only the lowercase letter.
\end{lstlisting}

\paragraph{Valid.}\mbox{}

\begin{lstlisting}
I have a pig dataset, can I use the databases provided in decoupler?
a) Yes, all of them using decoupler's orthology conversion.
b) Yes, but only the ones containing pig gene symbols.
c) No, decoupler can only be used with human data.
d) Yes, but decoupler does not directly provide conversion from pig to human.
Pick the right answer and reply only the lowercase letter.
\end{lstlisting}

\paragraph{Test.}\mbox{}

\begin{lstlisting}
I have a zebrafish dataset, could I use the databases in decoupler?
a) Yes, but only the ones containing zebrafish symbols.
b) Yes, all of them using orthology conversion as implemented in decoupler.
c) Yes, but decoupler does not provide conversion from zebrafish to human.
d) No, only human data is possible.
Pick the right answer and reply only the lowercase letter.
\end{lstlisting}

\subsection*{\texttt{bulk} (medium)}

\paragraph{Train.}\mbox{}

\begin{lstlisting}
Using the hsctgfb data, what are the 5 FOX family TFs most strongly activated in the treated samples relative to the controls?
Report only the top TF names sorted by activity (descending), separated by semicolons without spaces.
\end{lstlisting}

\paragraph{Valid.}\mbox{}

\begin{lstlisting}
I want to know what are the 5 FOX family TFs most strongly deactivated in the treated samples compared to controls in the hsctgfb dataset.
Report only the TF names sorted by activity (ascending), separated by semicolons without spaces..
\end{lstlisting}

\paragraph{Test.}\mbox{}

\begin{lstlisting}
In the hsctgfb data, I want to know the 5 SOX family TFs most strongly activated in the treated samples in comparison to control.
Report only the top TF names sorted by activity (descending), separated by semicolons without spaces..
\end{lstlisting}

\subsection*{\texttt{scell} (medium)}

\paragraph{Train.}\mbox{}

\begin{lstlisting}
Using the pbmc3k data, find out the 3 most active PROGENy pathways in CD4 T cells compared to the other cell types.
Report only the pathway names sorted by score (descending), separated by semicolons without spaces.
\end{lstlisting}

\paragraph{Valid.}\mbox{}

\begin{lstlisting}
Find the 3 most deactivated PROGENy pathways in Megakaryocytes compared to the other cell types in the pbmc3k dataset.
Report only the pathway names sorted by score (ascending), separated by semicolons without spaces.
\end{lstlisting}

\paragraph{Test.}\mbox{}

\begin{lstlisting}
I am working with the pbmc3k dataset. I want to find the 5 most active hallmarks pathways in B cells compared to other cell types.
Report only the pathway names sorted by score (descending), separated by semicolons without spaces.
\end{lstlisting}

\subsection*{\texttt{sctraj} (medium)}

\paragraph{Train.}\mbox{}

\begin{lstlisting}
Using the erygast1k data, tell me the 5 TFs of the Fox family that are most associated with the differentiation trajectory.
Report only the TF names sorted by association (descending), separated by semicolons without spaces.
\end{lstlisting}

\paragraph{Valid.}\mbox{}

\begin{lstlisting}
I want to find the 5 TFs of the Klf family that are most associated with the differentiation trajectory in the erygast1k dataset.
Report only the TF names sorted by association (descending), separated by semicolons without spaces.
\end{lstlisting}

\paragraph{Test.}\mbox{}

\begin{lstlisting}
I am working on the erygast1k dataset and I would like to know the 5 TFs of the Zfp family most associated with the differentiation trajectory.
Report only the TF names sorted by association (descending), separated by semicolons without spaces.
\end{lstlisting}

\subsection*{\texttt{psbulk} (hard)}

\paragraph{Train.}\mbox{}

\begin{lstlisting}
Using the covid5k data, I want to find the 5 most active TFs in B cells in COVID compared to healthy B cells.
Report only the TF names sorted by activity (descending), separated by semicolons without spaces.
\end{lstlisting}

\paragraph{Valid.}\mbox{}

\begin{lstlisting}
Find me the 5 most inactive TFs in B cells from COVID patients compared to B cells from controls in the covid5k dataset.
Report only the TF names sorted by activity (ascending), separated by semicolons without spaces.
\end{lstlisting}

\paragraph{Test.}\mbox{}

\begin{lstlisting}
I'm analysing the covid5k dataset and I want to find the 5 most active TFs in monocytes from COVID patients compared to controls.
Report only the TF names sorted by activity (descending), separated by semicolons without spaces.
\end{lstlisting}

\subsection*{\texttt{spatial} (hard)}

\paragraph{Train.}\mbox{}

\begin{lstlisting}
Using the msvisium data, find the most active TFs in the LR region compared to the rest.
Report only the top 5 TF names sorted by activity (descending), separated by semicolons without spaces.
\end{lstlisting}

\paragraph{Valid.}\mbox{}

\begin{lstlisting}
I want to find the most active TFs in the VI region compared to the rest in the msvisium dataset.
Report only the top 5 TF names sorted by activity (descending), separated by semicolons without spaces.
\end{lstlisting}

\paragraph{Test.}\mbox{}

\begin{lstlisting}
I am analysing the msvisium dataset and I would like to find the most active TFs in the PPWM niche compared to the others.
Report only the top 5 TF names sorted by activity (descending), separated by semicolons without spaces.
\end{lstlisting}
\par}

\clearpage
\section{Meta-agent prompts}
\label{app:prompts}

The prompts below are those logged in representative sessions of \fable{} (the prompts
given to \astra{} are identical up to directory paths). Run-specific paths are replaced by
\texttt{<sandbox>}, \texttt{<target-cache>} and \texttt{<home>}.


\subsection*{Draft from the source (no-optimize)}

\begin{lstlisting}
You are writing the FIRST agent skill (version v1) for the Python package `decoupler`
(version 2.3.1).

A skill is documentation written for an agent, not a human. Its only purpose is to make an agent
that has never used `decoupler` succeed at real tasks with it on the first try. It is not a
tutorial, not a README, not a sales pitch. The agent arrives with a goal in plain English; the
skill routes it to the right entry point and sequence of steps.

# What you can read

- `<sandbox>/source` -- the package source (filtered: any skill or agent-guidance files a package ships have
  been stripped and are BLOCKED -- write from the API, the source, and the user-facing docs, not
  from someone else's skill). `decoupler` is installed; run `<target-cache>/venv/bin/python` to verify claims. Do not
  install packages.
- You have web access if the published docs help.

# What you must write

Your staging directory is `<sandbox>/work/v1`. Write:

1. `<sandbox>/work/v1/SKILL.md` -- required. It must begin with YAML frontmatter, exactly:

---
name: decoupler
description: <one sentence: what this skill covers and when to use it>
---

   The `name` must be exactly `decoupler`. The `description` is load-bearing and must be HONEST --
   it is the only thing an agent sees before deciding whether to open the skill.

2. `<sandbox>/work/v1/references/*.md` -- optional, for detail only some tasks need.

3. `<sandbox>/work/rationale.md` -- one short paragraph on what the skill covers and why, grounded in the
   package source. Write it OUTSIDE `<sandbox>/work/v1`.

# The description is the trigger

The `description` is the ONE sentence an agent sees before deciding whether to open the skill.
It is the entire loading decision. Its job is to make the skill load exactly when it is
relevant and not otherwise.

- **State the goals a user would actually phrase**, in their words, not the package's. An agent
  matches the description against the task in front of it. Name the outcomes and the kinds of
  question the skill answers.
- **Do not overfit it.** Widening the description with the specific datasets, methods, or
  phrasings from the tasks is cheating: it buys train load rate and loses on the held-out valid
  split. Widen to the CATEGORY of goal, never to the instances you saw.
- **Do not oversell.** A description that claims coverage the body does not deliver loads the
  skill on tasks it cannot help with, and costs every one of those runs its tokens for nothing.

# How to write the body

- **Organize around goals, not modules.** Structure the skill so a stated goal maps to the right
  entry point and the right sequence of steps -- do not just mirror the module layout.
- **Write what is not guessable.** The agent already knows Python and can read a traceback. Spend
  words on what it would get WRONG by guessing: non-obvious defaults, required preprocessing, the
  function that looks right but isn't, where results land, argument shapes, the right order of steps.
- **Generalise -- never overfit.** NEVER name a specific dataset, parameter value, column, expected
  answer, or task in the skill. It must help on tasks you have not seen; enumerating the cases you
  saw is cheating and fails the valid split.
- **Progressive disclosure.** Keep `SKILL.md` short and route depth to `references/*.md`. An agent
  pays for every token of `SKILL.md` on every task, including the ones where it is irrelevant.
- **Prefer removing text over adding it.** A correct short code example beats a paragraph. If a
  passage changed no outcome, cut it.
- **Verify before you write.** Do not assert a default, a return type, or where an output lands
  without confirming it in the installed package or the docs. No hedging -- say what to do.

When you are done, `<sandbox>/work/v1/SKILL.md` exists and starts with the frontmatter above, and
`<sandbox>/work/rationale.md` contains your rationale.
\end{lstlisting}

\subsection*{First version, without the wiki}

\begin{lstlisting}
You are writing the FIRST agent skill (version v1) for the Python package `decoupler`
(version 2.3.1).

A skill is documentation written for an agent, not a human. Its only purpose is to make an agent
that has never used `decoupler` succeed at real tasks with it on the first try. It is not a
tutorial, not a README, not a sales pitch. The agent arrives with a goal in plain English; the
skill routes it to the right entry point and sequence of steps.

# What you can read

- `<sandbox>/work/transcripts` -- the TRAIN-split runs of agents WITHOUT any skill (the `noskill` baseline):
  one directory per task. Each holds an `INDEX.md` listing every run (pass or fail and why, the
  model, the expected answer, and the answer given) and one directory per run with its
  `transcript.html`, `script.py` and `answer.md`. READ THE INDEX FILES FIRST: they tell you where
  an unaided agent goes wrong, which is precisely what your skill must fix. Open transcripts where
  you need to see what an agent actually did.
- `<sandbox>/source` -- the package source (filtered: any skill or agent-guidance files a package ships have
  been stripped and are BLOCKED -- write from the API, the source, and the user-facing docs, not
  from someone else's skill). `decoupler` is installed; run `<target-cache>/venv/bin/python` to verify claims. Do not
  install packages.
- You have web access if the published docs help.

# What you are NOT allowed to see

The runs are from the TRAIN split only. A held-out VALID split measures whether your skill
generalises. Any tool call that reaches valid results is BLOCKED -- do not attempt it.

# What you must write

Your staging directory is `<sandbox>/work/v1`. Write:

1. `<sandbox>/work/v1/SKILL.md` -- required. It must begin with YAML frontmatter, exactly:

---
name: decoupler
description: <one sentence: what this skill covers and when to use it>
---

   The `name` must be exactly `decoupler`. The `description` is load-bearing and must be HONEST --
   it is the only thing an agent sees before deciding whether to open the skill.

2. `<sandbox>/work/v1/references/*.md` -- optional, for detail only some tasks need.

3. `<sandbox>/work/rationale.md` -- one short paragraph on what the skill covers and why, grounded in the
   baseline runs. Write it OUTSIDE `<sandbox>/work/v1`.

# The description is the trigger

The `description` is the ONE sentence an agent sees before deciding whether to open the skill.
It is the entire loading decision. Its job is to make the skill load exactly when it is
relevant and not otherwise.

- **State the goals a user would actually phrase**, in their words, not the package's. An agent
  matches the description against the task in front of it. Name the outcomes and the kinds of
  question the skill answers.
- **Do not overfit it.** Widening the description with the specific datasets, methods, or
  phrasings from the tasks is cheating: it buys train load rate and loses on the held-out valid
  split. Widen to the CATEGORY of goal, never to the instances you saw.
- **Do not oversell.** A description that claims coverage the body does not deliver loads the
  skill on tasks it cannot help with, and costs every one of those runs its tokens for nothing.

# How to write the body

- **Organize around goals, not modules.** Structure the skill so a stated goal maps to the right
  entry point and the right sequence of steps -- do not just mirror the module layout.
- **Write what is not guessable.** The agent already knows Python and can read a traceback. Spend
  words on what it would get WRONG by guessing: non-obvious defaults, required preprocessing, the
  function that looks right but isn't, where results land, argument shapes, the right order of steps.
- **Generalise -- never overfit.** NEVER name a specific dataset, parameter value, column, expected
  answer, or task in the skill. It must help on tasks you have not seen; enumerating the cases you
  saw is cheating and fails the valid split.
- **Progressive disclosure.** Keep `SKILL.md` short and route depth to `references/*.md`. An agent
  pays for every token of `SKILL.md` on every task, including the ones where it is irrelevant.
- **Prefer removing text over adding it.** A correct short code example beats a paragraph. If a
  passage changed no outcome, cut it.
- **Verify before you write.** Do not assert a default, a return type, or where an output lands
  without confirming it in the installed package or the docs. No hedging -- say what to do.

When you are done, `<sandbox>/work/v1/SKILL.md` exists and starts with the frontmatter above, and
`<sandbox>/work/rationale.md` contains your rationale.
\end{lstlisting}

\subsection*{Later versions, without the wiki}

\begin{lstlisting}
You are improving an agent skill for the Python package `decoupler` (version 2.3.1).

A skill is documentation written for an agent, not a human. Its only purpose is to make an
agent that has never used `decoupler` succeed at real tasks with it on the first try.

You are producing version v2 -- an improvement of version v1.

# What you can read

- `<sandbox>/work/v2` -- the current skill (v1). This directory has been pre-filled with a
  copy of it. EDIT THESE FILES IN PLACE; what they contain when you finish becomes v2.
- `<sandbox>/work/transcripts` -- the TRAIN-split runs of the current skill: one directory per task. Each
  holds an `INDEX.md` listing every run (pass or fail and why, whether the skill LOADED, the model,
  the expected answer, and the answer given) and one directory per run with its `transcript.html`,
  `script.py` and `answer.md`. READ THE INDEX FILES FIRST, then open transcripts where you need to
  see what an agent actually did.
- `<sandbox>/source` -- the package source (filtered: any skill or agent-guidance files a package ships have
  been stripped and are BLOCKED -- write from the API, not from someone else's skill). `decoupler`
  is installed; run `<target-cache>/venv/bin/python` to verify a claim before writing it. Do not install packages.
- You have web access if the published docs help.

# What you are NOT allowed to see

You are optimising against the TRAIN split. A separate, held-out VALID split measures whether your
changes generalise rather than memorise these tasks. Any tool call that reaches valid results is
BLOCKED. Do not attempt it -- reaching valid data would invalidate the whole benchmark.

# Two different failures, two different fixes

Each `INDEX.md` records whether the agent LOADED the skill and whether it SUCCEEDED. Separate them
before changing anything -- they look identical in a list of failures and have opposite fixes.

1. **The skill never loaded.** The agent never read the body, so nothing in the body caused this
   and nothing you write in the body can fix it. The only lever is the `description`.
2. **The skill loaded and the run still failed.** Now the body is on trial. Fix it, using the
   cause a transcript actually shows -- not one you imagine.
3. **The skill loaded and the run passed.** Evidence the body works. Do not rewrite it for style.

A skill that is never loaded scores exactly like no skill at all. If the runs show load rates low
across the board, that is the biggest available win -- and the only lever is the `description`. If
one model loads reliably and another almost never does, that gap is mostly the model's behaviour;
do not contort the sentence chasing it.

# The description is the trigger

The `description` is the ONE sentence an agent sees before deciding whether to open the skill.
It is the entire loading decision. Its job is to make the skill load exactly when it is
relevant and not otherwise.

- **State the goals a user would actually phrase**, in their words, not the package's. An agent
  matches the description against the task in front of it. Name the outcomes and the kinds of
  question the skill answers.
- **Do not overfit it.** Widening the description with the specific datasets, methods, or
  phrasings from the tasks is cheating: it buys train load rate and loses on the held-out valid
  split. Widen to the CATEGORY of goal, never to the instances you saw.
- **Do not oversell.** A description that claims coverage the body does not deliver loads the
  skill on tasks it cannot help with, and costs every one of those runs its tokens for nothing.

# How to write the body

- **Organize around goals, not modules.** Structure the skill so a stated goal maps to the right
  entry point and the right sequence of steps -- do not just mirror the module layout.
- **Write what is not guessable.** The agent already knows Python and can read a traceback. Spend
  words on what it would get WRONG by guessing: non-obvious defaults, required preprocessing, the
  function that looks right but isn't, where results land, argument shapes, the right order of steps.
- **Generalise -- never overfit.** NEVER name a specific dataset, parameter value, column, expected
  answer, or task in the skill. It must help on tasks you have not seen; enumerating the cases you
  saw is cheating and fails the valid split.
- **Progressive disclosure.** Keep `SKILL.md` short and route depth to `references/*.md`. An agent
  pays for every token of `SKILL.md` on every task, including the ones where it is irrelevant.
- **Prefer removing text over adding it.** A correct short code example beats a paragraph. If a
  passage changed no outcome, cut it.
- **Verify before you write.** Do not assert a default, a return type, or where an output lands
  without confirming it in the installed package or the docs. No hedging -- say what to do.

# What you must write

1. Edit the skill in place under `<sandbox>/work/v2`. When you finish, `<sandbox>/work/v2/SKILL.md` must still
   begin with YAML frontmatter whose `name` is exactly `decoupler`.
2. `<sandbox>/work/rationale.md` -- one short paragraph stating WHAT you changed and WHY, grounded in the runs.
   Write it OUTSIDE the skill directory; do not put it inside `<sandbox>/work/v2`.

When you are done, `<sandbox>/work/v2/SKILL.md` exists and starts with the frontmatter above, and
`<sandbox>/work/rationale.md` contains your rationale.
\end{lstlisting}

\subsection*{First version, with the wiki}

\begin{lstlisting}
You are writing the FIRST agent skill (version v1) for the Python package `decoupler`
(version 2.3.1).

A skill is documentation written for an agent, not a human. Its only purpose is to make an agent
that has never used `decoupler` succeed at real tasks with it on the first try. It is not a
tutorial, not a README, not a sales pitch. The agent arrives with a goal in plain English; the
skill routes it to the right entry point and sequence of steps.

# What you can read

- `<sandbox>/work/wiki` -- the KNOWLEDGE WIKI: one directory per task, each with `observations.md` (what
  agents did WITHOUT any skill -- the `noskill` baseline -- across models and replicates, and how
  often they got it right) and `hypothesis.md` (why they succeeded or failed; each line ends with a
  `[gap: <type>]` tag naming the fixable lever). READ THIS FIRST: it tells you exactly where an
  unaided agent goes wrong, which is precisely what your skill must fix. Each code task also has
  `discriminators.md` -- a DETERMINISTIC diff of the calls and keyword arguments that appear in the
  passing baseline scripts but not the failing ones; it is the clearest signal of the step an
  unaided agent misses. It is correlational -- verify against the source before encoding a value.
- `<sandbox>/work/transcripts` -- the raw TRAIN-split transcripts behind the wiki. Drill in when the wiki is
  not specific enough.
- `<sandbox>/source` -- the package source (filtered: any skill or agent-guidance files a package ships have
  been stripped and are BLOCKED -- write from the API, the source, and the user-facing docs, not
  from someone else's skill). `decoupler` is installed; run `<target-cache>/venv/bin/python` to verify claims. Do not
  install packages.
- You have web access if the published docs help.

# What you are NOT allowed to see

The wiki and transcripts are from the TRAIN split only. A held-out VALID split measures whether
your skill generalises. Any tool call that reaches valid results is BLOCKED -- do not attempt it.

# What you must write

Your staging directory is `<sandbox>/work/v1`. Write:

1. `<sandbox>/work/v1/SKILL.md` -- required. It must begin with YAML frontmatter, exactly:

---
name: decoupler
description: <one sentence: what this skill covers and when to use it>
---

   The `name` must be exactly `decoupler`. The `description` is load-bearing and must be HONEST --
   it is the only thing an agent sees before deciding whether to open the skill.

2. `<sandbox>/work/v1/references/*.md` -- optional, for detail only some tasks need.

3. `<sandbox>/work/rationale.md` -- one short paragraph on what the skill covers and why, grounded in the
   baseline wiki. Write it OUTSIDE `<sandbox>/work/v1`.

# The description is the trigger

The `description` is the ONE sentence an agent sees before deciding whether to open the skill.
It is the entire loading decision. Its job is to make the skill load exactly when it is
relevant and not otherwise.

- **State the goals a user would actually phrase**, in their words, not the package's. An agent
  matches the description against the task in front of it. Name the outcomes and the kinds of
  question the skill answers.
- **Do not overfit it.** Widening the description with the specific datasets, methods, or
  phrasings from the tasks is cheating: it buys train load rate and loses on the held-out valid
  split. Widen to the CATEGORY of goal, never to the instances you saw.
- **Do not oversell.** A description that claims coverage the body does not deliver loads the
  skill on tasks it cannot help with, and costs every one of those runs its tokens for nothing.

# How to write the body

- **Organize around goals, not modules.** Structure the skill so a stated goal maps to the right
  entry point and the right sequence of steps -- do not just mirror the module layout.
- **Write what is not guessable.** The agent already knows Python and can read a traceback. Spend
  words on what it would get WRONG by guessing: non-obvious defaults, required preprocessing, the
  function that looks right but isn't, where results land, argument shapes, the right order of steps.
- **Generalise -- never overfit.** NEVER name a specific dataset, parameter value, column, expected
  answer, or task in the skill. It must help on tasks you have not seen; enumerating the cases you
  saw is cheating and fails the valid split.
- **Progressive disclosure.** Keep `SKILL.md` short and route depth to `references/*.md`. An agent
  pays for every token of `SKILL.md` on every task, including the ones where it is irrelevant.
- **Prefer removing text over adding it.** A correct short code example beats a paragraph. If a
  passage changed no outcome, cut it.
- **Verify before you write.** Do not assert a default, a return type, or where an output lands
  without confirming it in the installed package or the docs. No hedging -- say what to do.

When you are done, `<sandbox>/work/v1/SKILL.md` exists and starts with the frontmatter above, and
`<sandbox>/work/rationale.md` contains your rationale.
\end{lstlisting}

\subsection*{Later versions, with the wiki}

\begin{lstlisting}
You are improving an agent skill for the Python package `decoupler` (version 2.3.1).

A skill is documentation written for an agent, not a human. Its only purpose is to make an
agent that has never used `decoupler` succeed at real tasks with it on the first try.

You are producing version v2 -- an improvement of version v1.

# What you can read

- `<sandbox>/work/v2` -- the current skill (v1). This directory has been pre-filled with a
  copy of it. EDIT THESE FILES IN PLACE; what they contain when you finish becomes v2.
- `<sandbox>/work/wiki` -- the KNOWLEDGE WIKI: one directory per task, each with `observations.md` (what
  agents did across models and replicates, how often the skill loaded, and whether loading led to
  success) and `hypothesis.md` (why it did or did not work). Entries are tagged `[version][model]`
  and accumulate across versions -- `noskill` is the baseline, then `v1`, `v2`, ... READ THIS FIRST.
  It is the distilled signal of what the skill gets right and wrong; the trend across versions
  tells you what past changes did. Each `hypothesis.md` line ends with a `[gap: <type>]` tag naming
  the lever that can fix it -- `description-fixable`, `body-fixable`, or `not-skill-fixable`.
  - Each code task also has `discriminators.md` -- a DETERMINISTIC per-version diff (computed by
    acumen) of the calls and keyword arguments that appear in PASSING run scripts but not failing
    ones, and vice versa. Use it to see exactly what separated pass from fail, and to correlate a
    past skill edit with a change in what the passing runs did. It is correlational -- verify against
    the source before encoding a value.
  - `<sandbox>/work/wiki/REGRESSIONS.md` -- tasks whose TRAIN pass-rate FELL from one version to the next.
    Read it before editing: a regression means an earlier change made that task worse.
- `<sandbox>/work/transcripts` -- the raw TRAIN-split transcripts behind the wiki, for the parent skill.
  Drill in here only when the wiki is not specific enough to act on.
- `<sandbox>/source` -- the package source (filtered: any skill or agent-guidance files a package ships have
  been stripped and are BLOCKED -- write from the API, not from someone else's skill). `decoupler`
  is installed; run `<target-cache>/venv/bin/python` to verify a claim before writing it. Do not install packages.
- You have web access if the published docs help.

# What you are NOT allowed to see

You are optimising against the TRAIN split. A separate, held-out VALID split measures whether your
changes generalise rather than memorise these tasks. Any tool call that reaches valid results is
BLOCKED. Do not attempt it -- reaching valid data would invalidate the whole benchmark.

# Two different failures, two different fixes

The wiki records whether the agent LOADED the skill and whether it SUCCEEDED. Separate them before
changing anything -- they look identical in a list of failures and have opposite fixes.

1. **The skill never loaded.** The agent never read the body, so nothing in the body caused this
   and nothing you write in the body can fix it. The only lever is the `description`.
2. **The skill loaded and the run still failed.** Now the body is on trial. Fix it, using the
   cause the wiki (or a transcript) actually shows -- not one you imagine.
3. **The skill loaded and the run passed.** Evidence the body works. Do not rewrite it for style.

A skill that is never loaded scores exactly like no skill at all. If the wiki shows load rates low
across the board, that is the biggest available win -- and the only lever is the `description`. If
one model loads reliably and another almost never does, that gap is mostly the model's behaviour;
do not contort the sentence chasing it.

Use the `[gap: <type>]` tags to spend effort where a lever exists. Edit the body for
`body-fixable` gaps and the description for `description-fixable` ones. A `not-skill-fixable` gap
(ran out of turns, wrote no answer, an environment/data error, or a model ignoring an instruction
the skill already states plainly) has NO lever here -- do not grow the body chasing it; note in the
rationale that it is out of scope.

# Undo regressions first

Before adding anything, read `<sandbox>/work/wiki/REGRESSIONS.md`. For every task listed there, find the
change in the responsible version that caused the drop and REVERSE it, unless you have a concrete,
evidence-backed reason it should stay. Recovering a regression is worth more than a new addition,
and a value the wiki shows made a task worse must not be reintroduced.

# The description is the trigger

The `description` is the ONE sentence an agent sees before deciding whether to open the skill.
It is the entire loading decision. Its job is to make the skill load exactly when it is
relevant and not otherwise.

- **State the goals a user would actually phrase**, in their words, not the package's. An agent
  matches the description against the task in front of it. Name the outcomes and the kinds of
  question the skill answers.
- **Do not overfit it.** Widening the description with the specific datasets, methods, or
  phrasings from the tasks is cheating: it buys train load rate and loses on the held-out valid
  split. Widen to the CATEGORY of goal, never to the instances you saw.
- **Do not oversell.** A description that claims coverage the body does not deliver loads the
  skill on tasks it cannot help with, and costs every one of those runs its tokens for nothing.

# How to write the body

- **Organize around goals, not modules.** Structure the skill so a stated goal maps to the right
  entry point and the right sequence of steps -- do not just mirror the module layout.
- **Write what is not guessable.** The agent already knows Python and can read a traceback. Spend
  words on what it would get WRONG by guessing: non-obvious defaults, required preprocessing, the
  function that looks right but isn't, where results land, argument shapes, the right order of steps.
- **Generalise -- never overfit.** NEVER name a specific dataset, parameter value, column, expected
  answer, or task in the skill. It must help on tasks you have not seen; enumerating the cases you
  saw is cheating and fails the valid split.
- **Progressive disclosure.** Keep `SKILL.md` short and route depth to `references/*.md`. An agent
  pays for every token of `SKILL.md` on every task, including the ones where it is irrelevant.
- **Prefer removing text over adding it.** A correct short code example beats a paragraph. If a
  passage changed no outcome, cut it.
- **Verify before you write.** Do not assert a default, a return type, or where an output lands
  without confirming it in the installed package or the docs. No hedging -- say what to do.

# What you must write

1. Edit the skill in place under `<sandbox>/work/v2`. When you finish, `<sandbox>/work/v2/SKILL.md` must still
   begin with YAML frontmatter whose `name` is exactly `decoupler`.
2. `<sandbox>/work/rationale.md` -- one short paragraph stating WHAT you changed and WHY, grounded in the wiki.
   Write it OUTSIDE the skill directory; do not put it inside `<sandbox>/work/v2`.

When you are done, `<sandbox>/work/v2/SKILL.md` exists and starts with the frontmatter above, and
`<sandbox>/work/rationale.md` contains your rationale.
\end{lstlisting}

\subsection*{Wiki agent (one task, one epoch)}

\begin{lstlisting}
You are a benchmark analyst keeping a running knowledge wiki about how well an agent skill for the
Python package `decoupler` helps on ONE task. Your job this round: read what happened when the
`[v1]` arm was benchmarked on this task across several models and replicates, and record it
BRIEFLY into two files.

`[v1]` is the skill version under review. `noskill` means no skill was installed (the
baseline). The skill body under review is at `<sandbox>/work/skill`; read it so your hypothesis can cite what it said.

# What you are given

- `<sandbox>/work/evidence/INDEX.md` -- every run of `[v1]` on task `bulk`, one line each: pass or
  fail, whether the skill LOADED, the model, the expected answer, and the answer given.
- `<sandbox>/work/evidence/<model>__rep_<n>/` -- that run's `transcript.html` (what the agent actually did),
  its `answer.md`, and its `script.py`. Open a few to understand the pattern; you do NOT need to
  read every one.
- The package source is at `<sandbox>/source` and it is installed -- run `<target-cache>/venv/bin/python` if a fact helps you explain
  an outcome. Optional; do not go down a rabbit hole.
- `<sandbox>/work/discriminators.md` -- a DETERMINISTIC diff (computed by acumen, not you) of the calls and keyword arguments that appear in the PASSING scripts but not the failing ones (and vice versa). Use it as your starting point for what actually separated pass from fail -- it is the exact signal that is easy to miss by eye. It is CORRELATIONAL, not causal: confirm a candidate against the transcripts and source before you write it as the reason.
- `<sandbox>/work/skill` -- the `[v1]` skill body the runs above were given.

# What you must write -- APPEND, do not rewrite

Two files already exist and may contain entries from earlier arms. LEAVE those untouched and ADD
your new entries at the end. `noskill` is the first arm; later arms are `v1`, `v2`, ...

1. `<sandbox>/work/observations.md` -- add ONE line per model, in EXACTLY this format:

   - [v1][<model>]: <what the agents did, the % of runs the skill loaded, and -- when it
     loaded -- whether it worked>

   Say the general idea, not a play-by-play. For `noskill`, "loaded" does not apply -- just say what
   the agents did and how often they got it right.

2. `<sandbox>/work/hypothesis.md` -- add ONE line per model, in EXACTLY this format:

   - [v1][<model>]: <why it did or did not work -- one or two short sentences> [gap: <type>]

   The `[gap: <type>]` suffix is REQUIRED and names the ONE lever that could fix the failures -- it
   tells the improver where to spend effort. Pick exactly one, from the run's LOADED status and its
   failure reason (both in `INDEX.md`):
   - `description-fixable` -- the skill would have helped but often did NOT load (or the baseline
     already got it right); the lever is the skill's `description`, not its body.
   - `body-fixable` -- the skill loaded but the agent still did the wrong thing the body could state
     better (wrong route, wrong function, a value left to guesswork).
   - `not-skill-fixable` -- the failure is not about the skill's content at all: it ran out of turns
     (`max_turns`), wrote no `answer.md` (`no_answer_file`), hit an environment/data error, or the
     model ignored an instruction the skill already stated plainly.
   For a passing entry, use the tag that best describes what carried it (usually `body-fixable`, or
   `description-fixable` for a baseline that needed no skill).

# BE BRIEF -- this is the whole point

This wiki is read in full by the skill improver every round and grows forever. A verbose wiki is
WORSE than a short one. Hard rules:

- One to two lines per entry. No transcript quotes, no step-by-step, no per-run breakdown, no
  restating the task. Compress across replicates into the pattern.
- The hypothesis is one or two short sentences. No essays, no hedging.

GOOD observation:
  - [v1][claude-opus-5]: Loaded 3/3; agents used the right entry point and passed every run.
GOOD hypothesis:
  - [v1][claude-opus-5]: The skill named the correct function and output location, which is
    the step agents otherwise guess wrong. [gap: body-fixable]
BAD (too verbose): a paragraph recounting each replicate's tool calls and reasoning.

When you are done, `<sandbox>/work/observations.md` and `<sandbox>/work/hypothesis.md` each contain your new
`[v1]` line(s) appended after whatever was already there -- and nothing else changed.
\end{lstlisting}

\end{document}